\documentclass[11pt]{article}
\usepackage[T1]{fontenc}
\usepackage[utf8]{inputenc}
\usepackage{mathpazo}
\usepackage{microtype}
\usepackage[margin=1in]{geometry}
\usepackage{amsmath,amssymb}
\usepackage{graphicx}
\usepackage{float}
\usepackage{booktabs}
\usepackage{tabularx}
\usepackage{xcolor}
\usepackage{etoolbox}
\usepackage[numbers,sort&compress]{natbib}
\usepackage{authblk}
\usepackage[font=small,labelfont=bf,labelsep=period]{caption}
\usepackage{tikz}
\usetikzlibrary{arrows.meta}
\usepackage[hidelinks]{hyperref}
\usepackage{url}
\makeatletter
\patchcmd{\NAT@citexnum}{--\NAT@penalty}{-\NAT@penalty}{}{\PackageWarning{PyroSTEF}{citation-range patch failed}}
\makeatother
\newcommand{\tablefooter}[1]{\par\smallskip{\footnotesize #1\par}}

\newcommand{\backsec}[2]{\par\medskip\noindent\textbf{#1:} #2\par}

\title{PyroSTEF: Spatiotemporal Fusion of Multispectral Satellite Observations and Environmental Context for Wildfire Progression Forecasting}
\author[1,*]{Md Abdullah Al Mazid}
\author[2]{Malek Adjouadi}
\author[1]{Naphtali Rishe}
\affil[1]{High Performance Database Research Center, Knight Foundation School of Computing and Information Sciences, Florida International University, Miami, FL 33199, USA}
\affil[2]{Center for Advanced Technology and Education, Department of Electrical and Computer Engineering, College of Engineering and Computing, Florida International University, Miami, FL 33174, USA}
\affil[ ]{\texttt{mazid.rafee@gmail.com}, \texttt{adjouadi@fiu.edu}, \texttt{rishen@fiu.edu}}
\affil[*]{Corresponding author: \texttt{mazid.rafee@gmail.com}}

\date{}

\begin{document}
\maketitle

\begin{abstract}
Accurate forecasting of wildfire progression is critical for proactive disaster management, effective resource allocation, and mitigating the adverse impacts of wildfires on human communities and ecosystems. Forecasting wildfire progression from satellite image time series requires distinguishing predictive evidence from historical observations that may no longer reflect the evolving fire front. Increasing the observation history alone does not guarantee improved forecasting. We introduce PyroSTEF, a spatiotemporal fusion framework that jointly represents multispectral Visible Infrared Imaging Radiometer Suite (VIIRS) observations, burned-area (BA) history, and environmental context. Its spatial encoder-decoder combines residual feature learning, channel recalibration, and multiscale context extraction while preserving observation-specific features. A globally learned temporal fusion mechanism integrates these representations before pixel-level prediction. TS-SatFire is a publicly available satellite image time-series benchmark dataset for wildfire detection and progression prediction. On TS-SatFire, uniform aggregation yields mean micro-averaged F1 scores of 0.404 and 0.235 for two and six observations, respectively, while our proposed PyroSTEF achieves $0.612\pm0.023$ (five-seed mean $\pm$ sample SD) with six observations. The initialization-paired comparison at fixed history length yields a micro-F1 gain of 0.386. Five retrained TS-SatFire configurations achieve 0.371 to 0.398 under the common evaluation protocol. The learned fusion assigns greater weight to recent observations, with a mean coefficient of 0.616 for the latest observation. Removing environmental covariates reduces micro-F1 to 0.541, demonstrating their complementary predictive contribution within the framework. These findings highlight the importance of temporal evidence integration and environmental context for forecasting benchmark-defined changes in observed burned area.

\medskip\noindent\textbf{Keywords:} wildfire progression prediction; VIIRS; multispectral remote sensing; spatiotemporal learning; temporal fusion; burned area; environmental covariates; deep learning; TS-SatFire
\end{abstract}

	\section{Introduction}\label{sec:intro}
	Wildfire progression forecasting aims to predict which locations will burn after the most recent observation. It therefore differs from detecting active thermal anomalies or mapping accumulated burned area. An accurate burned-area map at time $t$ does not, by itself, demonstrate that a model can anticipate the spatial increment at time $t+1$. Fire advance arises from the interplay of existing fire extent, fuel availability, wind, moisture, terrain and other factors whose influence varies across events and over time \cite{finney1998farsite,brown2023wildfire}. Satellite remote sensing offers broad, repeated observations of this evolving state. Daily acquisitions, however, remain discrete snapshots rather than continuous measurements of the physical fire front.
	
	The Visible Infrared Imaging Radiometer Suite (VIIRS) provides visible, shortwave and thermal infrared measurements that are widely used for wildfire monitoring \cite{schroeder2014viirs}. TS-SatFire \cite{zhao2025tssatfire} unifies VIIRS sequences with environmental layers and with labels for active-fire detection, burned-area mapping and progression forecasting. Its baseline comparison spans convolutional and transformer architectures across several observation lengths. For six-day 3D segmentation backbones, the reported progression F1 lies between 0.35 and 0.38, well below the scores of the same architectures on detection. These results underscore the difficulty of predicting future change rather than reconstructing fire evidence that is already visible. In the same study, the window-length ablation for SwinUNETR-3D yields progression F1 of 0.374, 0.354 and 0.366 for six, four and two input days. Longer histories therefore do not translate into a consistent gain. Its single-feature zeroing analysis further shows that most inputs other than VIIRS bands I2 and M11 have little measurable influence on progression F1. The authors accordingly suggest that naive concatenation may be an ineffective fusion strategy.
	
	Mavros and Katsaros subsequently proposed SpaSE-UNet3D \cite{mavros2026spase}. The model combines spatial-only $(1,3,3)$ kernels, squeeze-and-excitation (SE) feature gating, a multiscale atrous spatial pyramid and temporal mean pooling. Their study also identifies benchmark limitations: missing or ambiguously encoded labels, limited spatial crop coverage and discrepancies between the reference evaluation and pixel-micro evaluation. The published SpaSE progression score with two input days is $0.385\pm0.022$ micro-F1. Because the two studies differ in aggregation, crop placement and threshold selection, their scores cannot be ranked against each other directly.
	
	These findings raise a fundamental question for satellite-based progression forecasting: how can a model exploit a longer observation history without diluting evidence of the current fire state? Older observations may provide useful historical context but can also contain fire patterns that no longer characterize the latest observed extent. Equal aggregation does not distinguish their predictive relevance. PyroSTEF addresses this problem by preserving observation-specific representations throughout multiscale spatial feature extraction and learning their relative contributions to the forecast. The framework uses global temporal coefficients rather than sample-dependent attention, a design motivated by the limited number of independent training events.
	
	Temporal evidence alone does not describe all conditions associated with fire propagation. PyroSTEF integrates spatially aligned vegetation, meteorological, drought, terrain, and land-cover variables with multispectral observations and burned-area (BA) history. This enables the spatial representation to incorporate environmental context before temporal fusion. The limited effect of auxiliary variables reported in TS-SatFire motivates a controlled assessment of their joint predictive contribution within this framework.
	
	This study makes three contributions. First, it introduces PyroSTEF, an integrated spatiotemporal forecasting framework that combines multisource input representation, multiscale spatial learning, and global temporal evidence fusion. It learns the relative importance of ordered observations while preserving their spatial structure until prediction. Second, it characterizes the relationship between observation history and temporal aggregation. Under the aligned protocol, increasing the history from two to six observations with uniform pooling reduces micro-F1 from 0.404 to 0.235, whereas learned six-observation fusion achieves 0.612. An initialization-paired control isolates the contribution of learned fusion at fixed history length. Third, it quantifies the joint predictive contribution of environmental context beyond multispectral observations and BA history. The framework and its ablations are evaluated alongside five retrained TS-SatFire configurations using matched target windows, validation-only threshold selection, five-seed reporting, and fire-level uncertainty analysis.
	
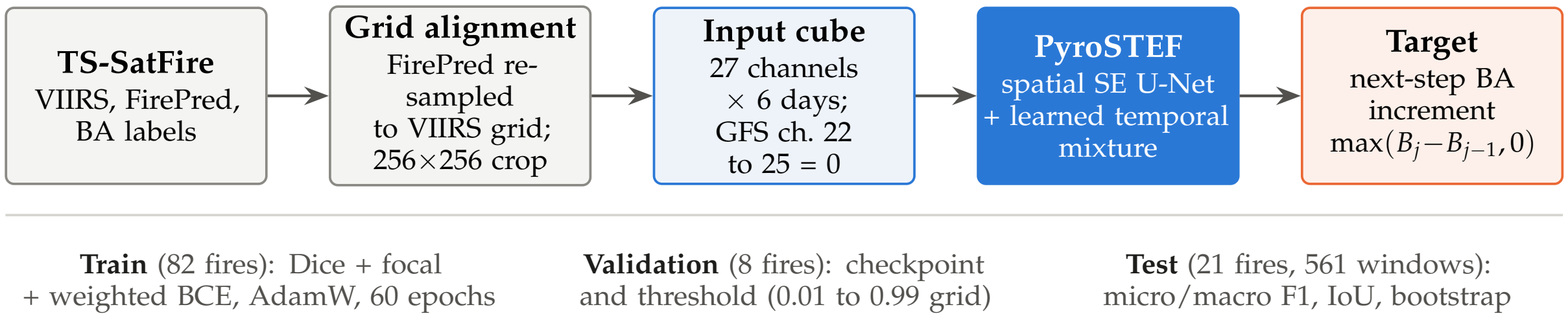
\begin{figure}[H]
		\centering\resizebox{\linewidth}{!}{{\renewcommand\scriptsize{\fontsize{7}{8}\selectfont}%
  \renewcommand\footnotesize{\fontsize{8}{9.5}\selectfont}%
  \renewcommand\small{\fontsize{9}{11}\selectfont}%
  \renewcommand\normalsize{\fontsize{10}{12}\selectfont}
\definecolor{encF}{HTML}{EEF3FA}\definecolor{encE}{HTML}{2A78D6}
\definecolor{aspF}{HTML}{FDF0EA}\definecolor{aspE}{HTML}{EB6834}
\definecolor{inkA}{HTML}{1D1D1B}\definecolor{inkB}{HTML}{52514E}\definecolor{inkC}{HTML}{8A8984}
\definecolor{gry}{HTML}{F4F4F2}\definecolor{grd}{HTML}{D6D5D0}
\begin{tikzpicture}[font=\scriptsize, >=Stealth, x=1cm, y=1cm,
  st/.style={draw, rounded corners=2pt, line width=0.6pt, align=center, text width=2.15cm,
             minimum height=1.55cm, inner sep=2pt},
  hd/.style={font=\footnotesize\bfseries},
  flow/.style={->, line width=0.7pt, draw=inkB}]
\node[st, fill=gry, draw=inkC] (a) at (1.2,0) {{\footnotesize\bfseries TS-SatFire}\\[1pt]VIIRS, FirePred,\\BA labels};
\node[st, fill=gry, draw=inkC] (b) at (4.05,0) {{\footnotesize\bfseries Grid alignment}\\[1pt]FirePred resampled\\to VIIRS grid;\\$256{\times}256$ crop};
\node[st, fill=encF, draw=encE] (c) at (6.9,0) {{\footnotesize\bfseries Input cube}\\[1pt]27 channels\\$\times$ 6 days;\\GFS ch.\ 22 to 25 = 0};
\node[st, fill=encE, draw=encE, text=white] (d) at (9.75,0) {{\footnotesize\bfseries PyroSTEF}\\[1pt]spatial SE U-Net\\+ learned temporal\\mixture};
\node[st, fill=aspF, draw=aspE] (e) at (12.6,0) {{\footnotesize\bfseries Target}\\[1pt]next-step BA\\increment\\$\max(B_j{-}B_{j-1},0)$};
\foreach \u/\v in {a/b,b/c,c/d,d/e}{\draw[flow] (\u) -- (\v);}
\draw[grd, line width=0.6pt] (0.05,-1.05) -- (13.75,-1.05);
\node[align=center, text=inkB, text width=4.3cm] at (2.3,-1.65) {\textbf{\textcolor{inkA}{Train}} (82 fires): Dice + focal\\+ weighted BCE, AdamW, 60 epochs};
\node[align=center, text=inkB, text width=4.3cm] at (6.9,-1.65) {\textbf{\textcolor{inkA}{Validation}} (8 fires): checkpoint\\and threshold (0.01 to 0.99 grid)};
\node[align=center, text=inkB, text width=4.3cm] at (11.5,-1.65) {\textbf{\textcolor{inkA}{Test}} (21 fires, 561 windows):\\micro/macro F1, IoU, bootstrap};
\end{tikzpicture}}}
		\caption{Overview of the evaluated wildfire progression workflow. Aligned historical VIIRS, FirePred, and burned-area features are mapped to the burned-area increment at the next observation, defined in Equation~\eqref{eq:target}. Model and decision-threshold selection rely on validation data only. The loss and optimizer shown apply to the four PyroSTEF configurations.}\label{fig:workflow}
	\end{figure}

	All models use common data partitions, preprocessing procedures, matched target windows, and evaluation criteria, collectively referred to as the \emph{aligned protocol} (Section~\ref{sec:protocol}). The TS-SatFire baselines use a standardized training configuration based on the reference study, as described in Section~\ref{sec:ablation}. The four primary configurations are \emph{PyroSTEF (E1)}, the proposed six-observation model; \emph{ENV-0}, the same model without environmental covariates; \emph{TS2}, a two-observation SpaSE-style model with mean pooling; and \emph{UNIFORM}, the six-observation model with frozen uniform weights. Figure~\ref{fig:workflow} outlines the evaluated workflow.
	
	\unskip
	
	\section{Related Work}\label{sec:related}
	\subsection{Multispectral wildfire observation and progression datasets}
	Operational fire observation has historically relied on satellite thermal-anomaly detections and burned-area products, including the VIIRS active-fire and Moderate Resolution Imaging Spectroradiometer (MODIS) product families \cite{schroeder2014viirs,giglio2016modis}. Burned-area mapping from temporal satellite imagery has also been addressed with learned sequence models \cite{pinto2020burned}. Such methods perform state estimation. Forward progression prediction, by contrast, requires inference about a future spatial pattern that is not yet visible. Physical simulators such as FARSITE represent fire behavior through mechanistic and empirical relations \cite{finney1998farsite}. Learned methods instead infer the outcome from historical observations and environmental context.
	
	Machine learning now spans much of wildfire science, from danger and susceptibility mapping to spread prediction \cite{jain2020mlwildfire}. Early data-driven forecasting efforts include FireCast \cite{radke2019firecast}, the Next Day Wildfire Spread dataset \cite{huot2022nextday} and WildfireSpreadTS \cite{gerard2023wildfirespreadts}. These studies established the value of combining recent fire masks with environmental covariates and temporal histories. They also exposed considerable variation in geographic scope and labeling protocols. More recent work extends both benchmarks and models. WSTS+ enlarges the WildfireSpreadTS record and reports improved time-series models \cite{lahrichi2026wstsplus}. CNN-BiLSTM couples convolutional and recurrent modules for near-real-time daily spread prediction from VIIRS-based inputs \cite{marjani2024cnnbilstm}. A comparative study of CNN and transformer spread models applies explainability methods to identify the inputs on which these networks rely, including the previous fire mask \cite{zhou2025cnntransformer}. Mesogeos provides a Mediterranean datacube for wildfire danger and burned-area modeling \cite{kondylatos2023mesogeos}. TS-SatFire \cite{zhao2025tssatfire} offers a complementary VIIRS-centered dataset, with fire records from 2017 to 2020 for development and designated U.S. fires from 2021 for progression testing. Its environmental sources include vegetation indices, daily meteorological fields, terrain, land cover and forecast products, each at its own native resolution \cite{abatzoglou2013gridmet,gorelick2017gee,sullamenashe2019landcover}.
	
	\subsection{TS-SatFire and SpaSE-UNet3D as reference architectures}
	TS-SatFire compares 3D U-Net, Attention U-Net, UNETR and SwinUNETR variants for progression prediction \cite{zhao2025tssatfire,ronneberger2015unet,cicek20163dunet,oktay2018attention,hatamizadeh2022unetr,hatamizadeh2022swinunetr} (published benchmark results in Table~\ref{tab:published}). With six input days, the reported prediction F1 is 0.375 for U-Net-3D, 0.374 for SwinUNETR-3D, 0.371 for UNETR-3D and 0.354 for Attention U-Net-3D. A two-day SwinUNETR variant reaches 0.366. A three-seed repeat with SwinUNETR-3D yields $0.371\pm0.003$ F1. This spread is several times smaller than the $\pm0.022$ that SpaSE reports under pixel-level micro-aggregation, a difference that SpaSE discusses in relation to the aggregation convention, although other differences in the experiments may also contribute \cite{mavros2026spase}. Because TS-SatFire averages scores over frames and fires, these values serve as published context rather than as direct competitors under our protocol (Section~\ref{sec:relation}).
	
	SpaSE-UNet3D \cite{mavros2026spase} addresses the short observation length by removing temporal convolutional mixing while retaining spatial feature learning and globally pooled SE channel gates \cite{hu2018se}. Its progression variant employs a four-stage encoder-decoder and an atrous spatial pyramid pooling (ASPP) bottleneck \cite{chen2018deeplab}. The decoder features are then averaged equally over the temporal axis before a 2D output head. The published five-seed micro-F1 of $0.385\pm0.022$ over the full 24-fire test roster is accompanied by an audit of label coverage and scoring conventions. That audit identifies spatial crop coverage as a factor associated with per-fire progression accuracy. Our SpaSE-style implementation uses the same preprocessing and evaluation protocol as the other models and serves as the protocol-matched comparator in Section~\ref{sec:results}.
	
	\subsection{Temporal aggregation in satellite image time series}
	U-Net skip connections supply multiscale spatial detail \cite{ronneberger2015unet}, SE supplies globally conditioned channel gates \cite{hu2018se}, and ASPP captures spatial context across multiple receptive fields \cite{chen2018deeplab}. None of these components, however, specifies how decoded features from different observation days should be combined. Uniform pooling assigns the same aggregation coefficient to all temporal observations. We examine the alternative of learning global frame importance through a compact parametric formulation. This formulation uses fewer trainable fusion parameters than typical temporal transformers or feature-conditioned attention mechanisms. It can also be ablated without altering the number or geometry of the spatial convolutional layers. In satellite image time series more broadly, temporal attention encoders such as U-TAE \cite{garnot2021utae} and factorized temporo-spatial transformers such as TSViT \cite{tarasiou2023tsvit} learn input-dependent temporal weighting. PyroSTEF instead learns a compact, input-independent temporal weighting to limit fusion complexity given the number of independent training events.
	
	\section{Study Data and Prediction Task}\label{sec:data}
	\subsection{Satellite observations and environmental context}
	The dataset is derived from TS-SatFire \cite{zhao2025tssatfire}. We use per-event GeoTIFF observations from the VIIRS\_Day, VIIRS\_Night, and FirePred streams together with the burned-area (BA) mask. For each input observation, the model tensor retains 27 channels. Throughout, input days denote ordered observation steps and need not be consecutive calendar days. These comprise eight VIIRS measurements, 18 selected FirePred bands and one BA mask from the same observation. The VIIRS channels correspond to daytime I1 to I5 and M11, together with nighttime I4 and I5. FirePred source band 3 (total precipitation) is omitted in this implementation, leaving 18 auxiliary channels. A separate surface precipitation band remains among the selected variables. The input tensor is $X\in\mathbb{R}^{B\times27\times T\times256\times256}$, with $T=6$ for the main framework and $T=2$ for the short-history baseline.
	
	FirePred includes the normalized difference vegetation index (NDVI) and two-band enhanced vegetation index (EVI2; raster descriptor \texttt{EVI2\_last}, termed EVI in the dataset publication). It also contains weather and drought indicators, terrain characteristics, land cover, and forecast products. Because the native products differ in spatial resolution, the preprocessing pipeline aligns FirePred information to the VIIRS grid, reprojecting rasters where necessary, before extracting a shared spatial crop. This alignment ensures that each feature vector describes the same geographic pixel across observation modalities. The four forecast-oriented model channels, numbered 22 to 25, are deliberately zero-masked in all primary runs. According to the TS-SatFire dataset documentation \cite{zhao2025tssatfire}, these Global Forecast System (GFS) fields are 24-h averages of forecasts issued at the end of the current day. These fields are excluded to reduce dependence on historical forecast availability. The 27-channel tensor therefore contains 23 potentially informative channels. The results do not assess the contribution of the four masked forecast fields. The retained covariates are evaluated in a retrospective benchmark setting; operational data availability at forecast issuance requires separate assessment. Table~\ref{tab:channels} lists the individual variables in the model input, using the implemented raster-band indices and the published spectral and auxiliary variable descriptions of TS-SatFire. Table~\ref{tab:datasources} summarizes the original observation products and their nominal resolutions, with product specifications checked against original dataset records \cite{pyro_vnp13a1,abatzoglou2013gridmet,pyro_srtm,pyro_mcd12q1,pyro_gfs} and the Earth Engine catalogs for \href{https://developers.google.com/earth-engine/datasets/catalog/IDAHO_EPSCOR_GRIDMET}{GRIDMET} and \href{https://developers.google.com/earth-engine/datasets/catalog/NOAA_GFS0P25}{GFS}. The native product resolution should be distinguished from the common raster grid on which the model operates. Each observation is loaded independently, without cumulative maximum aggregation of thermal bands or cumulative union of BA masks. This differs from the cumulative BA input described for the published SpaSE-UNet3D progression model.
	
	\begin{table}[H]
		\caption{Input channel composition of the implemented PyroSTEF pipeline. Variable names follow the TS-SatFire dataset documentation and raster descriptors. Model indices are zero-based; source raster bands are one-based. Status refers to the full PyroSTEF configuration.}\label{tab:channels}
		\centering\small
		\begin{tabularx}{\textwidth}{r X l l}
			\toprule
			\textbf{Index} & \textbf{Variable} & \textbf{Source / band} & \textbf{Status}\\
			\midrule
			0 & VIIRS I1 (red) & VIIRS\_Day 1 & Retained\\
			1 & VIIRS I2 (near infrared) & VIIRS\_Day 2 & Retained\\
			2 & VIIRS I3 (shortwave infrared) & VIIRS\_Day 3 & Retained\\
			3 & VIIRS I4 (mid-infrared) & VIIRS\_Day 4 & Retained\\
			4 & VIIRS I5 (longwave infrared) & VIIRS\_Day 5 & Retained\\
			5 & VIIRS M11 (shortwave infrared) & VIIRS\_Day 6 & Retained\\
			6 & VIIRS I4 (mid-infrared) & VIIRS\_Night 1 & Retained\\
			7 & VIIRS I5 (longwave infrared) & VIIRS\_Night 2 & Retained\\
			8 & NDVI & FirePred 1 & Retained\\
			9 & EVI2 & FirePred 2 & Retained\\
			10 & Wind speed & FirePred 4 & Retained\\
			11 & Wind direction & FirePred 5 & Retained\\
			12 & Minimum temperature & FirePred 6 & Retained\\
			13 & Maximum temperature & FirePred 7 & Retained\\
			14 & Energy Release Component (ERC) & FirePred 8 & Retained\\
			15 & Specific humidity & FirePred 9 & Retained\\
			16 & Slope & FirePred 10 & Retained\\
			17 & Aspect & FirePred 11 & Retained\\
			18 & Elevation & FirePred 12 & Retained\\
			19 & Palmer Drought Severity Index (PDSI) & FirePred 13 & Retained\\
			20 & Land-cover class (LC\_Type1) & FirePred 14 & Retained\\
			21 & Surface precipitation & FirePred 15 & Retained\\
			22 & Forecast wind speed & FirePred 16 & Zero-masked\\
			23 & Forecast wind direction & FirePred 17 & Zero-masked\\
			24 & Forecast temperature & FirePred 18 & Zero-masked\\
			25 & Forecast specific humidity & FirePred 19 & Zero-masked\\
			26 & Observation-specific BA mask & VIIRS\_Day 8 & Retained\\
			\bottomrule
		\end{tabularx}
		\tablefooter{FirePred band 3 (total precipitation) is omitted. The VIIRS features are normalized using fixed band statistics; FirePred normalization uses training-data statistics. The BA-history mask is binary and unnormalized. ENV-0 additionally masks indices 8 to 21.}
	\end{table}
	\unskip
	
	The environmental inputs describe complementary factors associated with fire behavior. NDVI and EVI2 indicate vegetation condition and potential living-fuel availability. Wind, temperature, humidity, and precipitation characterize atmospheric conditions relevant to propagation and fuel moisture, while PDSI and ERC summarize drought and potential fire danger. Slope, aspect, and elevation characterize terrain-related controls on spread, and land-cover classes provide information on potential fuel types. These variables supplement the spectral and thermal evidence of current fire conditions in the VIIRS observations \cite{finney1998farsite,brown2023wildfire}. Their physical relevance motivates the channel selection, but does not establish their individual predictive contributions.
	
	\begin{table}[H]
		\caption{Source products and nominal product specifications for TS-SatFire (dataset source cited in Section~\ref{sec:data}). The BA-history row describes the nominal dataset grid; the other rows describe the source products.}\label{tab:datasources}
		\centering\small
		\begin{tabularx}{\textwidth}{X X l l}
			\toprule
			\textbf{Variables} & \textbf{Source product} & \textbf{Spatial} & \textbf{Temporal}\\
			\midrule
			VIIRS I1 to I5 & VNP02IMG / VNP03IMG & 375 m & 12 h\\
			VIIRS M11 & VNP02MOD / VNP03MOD & 750 m & 12 h\\
			NDVI, EVI2 & VNP13A1 & 500 m & 16-day composite\\
			Observed weather, ERC, PDSI & GRIDMET & 4638.3 m & Daily\\
			Slope, aspect, elevation & SRTMGL1 v003 & 30 m & Static\\
			Land cover & MODIS MCD12Q1.061 & 500 m & Annual\\
			GFS forecast fields & NOAA GFS0P25 & 27.83 km & 6-h issuance cycle\\
			BA history & TS-SatFire BA labels & 375 m & Per observation\\
			\bottomrule
		\end{tabularx}
	\end{table}
	\unskip
	
	\subsection{Prediction target and label encoding}
	The BA label resides in band~8 of the released VIIRS\_Day rasters. Following the label analysis of SpaSE-UNet3D \cite{mavros2026spase}, finite values identify burned pixels, whereas NaN marks unburned pixels in the encoded product. An entirely NaN (not-a-number) scene can also indicate absent supervision. For an observation index $j$, let $B_j(p)\in\{0,1\}$ denote the BA indicator of observation $j$ at pixel $p$, equal to one where band~8 is finite. As in TS-SatFire and SpaSE \cite{zhao2025tssatfire,mavros2026spase}, the progression target is
	\begin{equation}\label{eq:target}
		Y_{j}(p)=\max\bigl(B_{j}(p)-B_{j-1}(p),\,0\bigr),
	\end{equation}
	that is, the pixels marked as burned in observation $j$ but not in observation $j-1$. The target follows the benchmark convention and represents positive changes in the observed BA mask, not independently verified new burning. Because the observed BA record is not strictly cumulative, a substantial proportion of progression-target pixels correspond to previously observed burned areas. The reported scores should therefore be interpreted as performance on the benchmark-defined progression task. Input features exclude the target observation. When acquisitions are not calendar-contiguous, the task corresponds to forecasting the next available observation, which need not occur exactly 24~h after the last input.
	
	\subsection{Splits, eligibility and sampling}
	All configurations share matched target-window identities, so the two- and six-observation models predict the same target observations rather than different test populations. For the four primary configurations, windows require sufficient raster extent for the spatial crop and available BA supervision on the final input and target observations. A window is classified as positive for sampling if its progression target contains at least three positive pixels. Training retains positive windows and samples negative windows with probability 0.4 using a fixed sampling seed of 42. Of 1162 eligible training windows, 983 are retained across 82 fire events (857 positive and 126 sampled negative windows). Validation contains 135 windows from eight events, including 104 positive windows. Of the 24 fires on the official 2021 test roster, 21 contribute 561 of 710 candidate windows that satisfy the BA-validity and matched-window criteria; the remaining three contribute none. Of the retained test windows, 387 meet the positive-window sampling definition. These 561 windows constitute the primary test population, referred to as the \emph{full BA-valid population}. Two restricted sensitivity populations contain 18 fires (553 windows) and 16 fires (531 windows), corresponding to exclusions of 3 fires and 8 windows, and 5 fires and 30 windows, respectively, relative to the primary population. Their purpose is to quantify the sensitivity of the aggregate scores to evaluation-population restrictions. Their sizes coincide with the usable and measurable populations in SpaSE-UNet3D (Table~\ref{tab:published}), but their memberships are not assumed to be identical. Table~\ref{tab:splits} summarizes the populations. The full BA-valid population remains the basis of the primary comparisons.
	
	\begin{table}[H]
		\caption{Matched evaluation populations. All experimental configurations share these window identifiers; a non-contributing event contributes no pixel counts to the micro-averaged metric.}\label{tab:splits}
		\centering
		\begin{tabularx}{\textwidth}{l r r X}
			\toprule
			\textbf{Partition} & \textbf{Fire events} & \textbf{Windows} & \textbf{Purpose}\\
			\midrule
			Training & 82 & 983 & Shared training history and sampled negatives\\
			Validation & 8 & 135 & Model checkpoint and threshold selection\\
			Test, BA-valid primary & 21 & 561 & Main five-seed results; original roster 24\\
			Test, 18-fire subset & 18 & 553 & Sensitivity population\\
			Test, 16-fire subset & 16 & 531 & More restrictive sensitivity population\\
			\bottomrule
		\end{tabularx}
	\end{table}
	\unskip
	
\begin{figure}[H]
		\centering\includegraphics{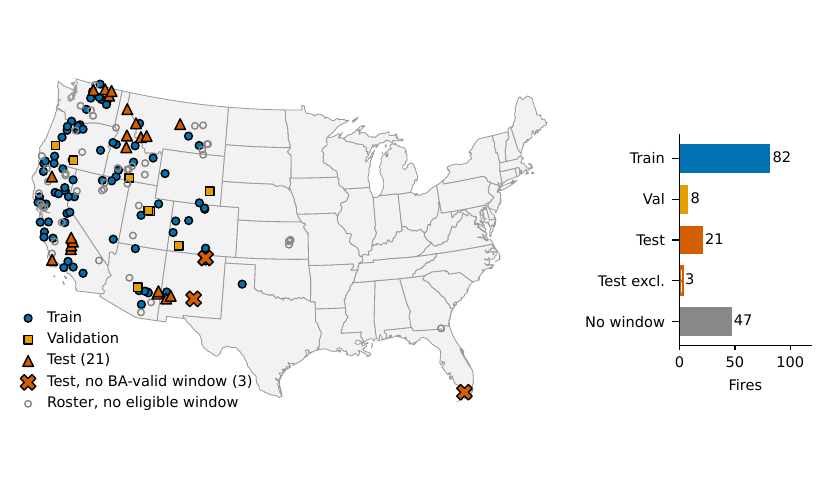}
		\caption{Locations of the TS-SatFire fire events, shown as event centroids from the dataset's region-of-interest files in an Albers equal-area projection. Markers distinguish the 82 training, 8 validation and 21 primary test fires. They also identify the 3 official test fires with no BA-valid window and the 47 roster fires with no eligible window under the aligned protocol. The bar panel repeats these counts.}\label{fig:map}
	\end{figure}

	Figure~\ref{fig:map} shows the locations of these events. Of the fires listed in the TS-SatFire training and validation rosters, 47 (42 training and 5 validation) have no window that satisfies the eligibility rules of the aligned protocol and are therefore unused.
	
	\unskip
	
	\section{Proposed Method: PyroSTEF}\label{sec:method}
	\subsection{Spatial feature extractor}\label{sec:spatial}
	The spatial encoder-decoder learns observation-specific representations of fire evidence and environmental context across multiple spatial scales. It integrates U-Net-style skip connections \cite{ronneberger2015unet}, squeeze-and-excitation (SE) channel recalibration \cite{hu2018se}, and atrous spatial pyramid pooling (ASPP) \cite{chen2018deeplab}. Spatially constrained $(1,3,3)$ convolutions preserve the temporal dimension throughout the encoder-decoder hierarchy, allowing multiscale spatial representations to be learned for each observation before temporal evidence fusion. The spatial backbone, composite loss, and two-observation mean-pooling baseline draw on the corresponding design choices of SpaSE-UNet3D \cite{mavros2026spase}. The input stem maps 27 channels to 64 through a bias-free $(1,3,3)$ convolution, 3D batch normalization (BN), and GELU activation. Each residual block applies two $(1,3,3)$ convolutions with BN and an intermediate GELU, followed by SE, residual addition, and GELU. The shortcut is the identity when channel widths match and otherwise a bias-free $1\times1\times1$ projection without BN. For a residual branch with $c$ channels, SE averages features over $T\times H\times W$. A bias-free two-layer fully connected mapping uses widths $c$, $\max(c/8,4)$, and $c$. ReLU and sigmoid activations produce channel-wise multipliers.
	
	The four encoder stages have widths 64, 128, 256, and 512, with $(1,2,2)$ max pooling after each stage, yielding a $16\times16$ bottleneck for a $256\times256$ input. ASPP comprises three $(1,3,3)$ convolutional branches with spatial dilation rates 1, 6, and 12. A fourth branch averages over the spatial axes while preserving time. It applies a $1\times1\times1$ convolution and broadcasts to the bottleneck grid. Each branch outputs 341 channels with BN and GELU. The 1364 concatenated channels are projected to 1024 by a $1\times1\times1$ convolution with BN and GELU. No dropout is used. The four decoder stages use biased transposed convolutions with kernel and stride $(1,2,2)$, reducing widths from 1024 to 512, 256, 128, and 64. At each scale, the upsampled tensor is concatenated with the encoder skip, and a residual SE block reduces the resulting $2c$ channels to $c$. Convolutional weights use Kaiming-normal initialization (fan-out), with BN scales initialized to one and offsets to zero. The final decoder representation is
	\begin{equation}
		F=f_{\theta}(X)\in\mathbb{R}^{B\times C\times T\times H\times W}, \qquad C=64,
	\end{equation}
	where neither spatial convolution nor spatial downsampling reduces the temporal dimension. The SE gates aggregate statistics over the temporal and spatial axes, allowing cross-observation interaction; during training, 3D batch normalization also computes shared statistics across those axes. At inference, the normalization statistics are fixed.
	
	\subsection{Global learned temporal fusion}
	The decoder retains an ordered sequence of spatial representations rather than collapsing the observation axis during spatial processing. PyroSTEF learns a normalized combination of these representations to construct a forecast-oriented feature map. The coefficients are optimized jointly with the spatial network and prediction head using progression supervision. Let $\boldsymbol{\ell}\in\mathbb{R}^{T_{\max}}$ contain trainable temporal logits, and let $s\in\mathbb{R}$ be a trainable scalar. Define a fixed prior $p_t$ that increases linearly from $-1$ to $1$ over the maximum supported history length, $T_{\max}=6$. For a window of length $T\le T_{\max}$, the mixing coefficients are
	\begin{equation}\label{eq:weights}
		w_t=\frac{\exp(\ell_t+s p_t)}{\sum_{k=1}^{T}\exp(\ell_k+s p_k)}, \qquad \sum_{t=1}^{T} w_t=1.
	\end{equation}
	The fused feature map is
	\begin{equation}\label{eq:fusion}
		Z_{b,c,h,w}=\sum_{t=1}^{T} w_t F_{b,c,t,h,w}.
	\end{equation}
	A 2D head maps $Z$ through a bias-free $3\times3$ convolution (64 to 32 channels), 2D BN, GELU, and a $1\times1$ convolution (32 to 1 channel). It returns pixelwise progression logits; sigmoid is applied for probability computation in the loss and evaluation, yielding $\hat Y(p)\in[0,1]$. The temporal fusion is parameterized by six logits and one scalar, and the complete PyroSTEF network has 24,279,568 trainable parameters. Both $\boldsymbol{\ell}$ and $s$ are initialized to zero, so the initial operator coincides with uniform $1/T$ mean pooling, $\bar F=\frac{1}{T}\sum_t F_t$.
	
\begin{figure}[H]
		\centering\resizebox{\linewidth}{!}{{\renewcommand\scriptsize{\fontsize{7}{8}\selectfont}%
  \renewcommand\footnotesize{\fontsize{8}{9.5}\selectfont}%
  \renewcommand\small{\fontsize{9}{11}\selectfont}%
  \renewcommand\normalsize{\fontsize{10}{12}\selectfont}
\definecolor{encF}{HTML}{EEF3FA}\definecolor{encE}{HTML}{2A78D6}
\definecolor{decF}{HTML}{E9F6F0}\definecolor{decE}{HTML}{1BAF7A}
\definecolor{aspF}{HTML}{FDF0EA}\definecolor{aspE}{HTML}{EB6834}
\definecolor{fusF}{HTML}{F3F1FC}\definecolor{fusE}{HTML}{6250D6}
\definecolor{inkA}{HTML}{1D1D1B}\definecolor{inkB}{HTML}{52514E}\definecolor{inkC}{HTML}{8A8984}
\definecolor{gry}{HTML}{F4F4F2}
\begin{tikzpicture}[
  font=\scriptsize, >=Stealth, x=1cm, y=1cm,
  blk/.style={draw, rounded corners=2pt, line width=0.6pt, align=center, minimum height=0.85cm, inner sep=2pt},
  enc/.style={blk, fill=encF, draw=encE, minimum width=1.9cm},
  dec/.style={blk, fill=decF, draw=decE, minimum width=1.9cm},
  flow/.style={->, line width=0.6pt, draw=inkB},
  skip/.style={->, densely dashed, line width=0.55pt, draw=inkC},
  ttl/.style={font=\footnotesize\bfseries, text=inkA},
]
\node[blk, fill=gry, draw=inkC, minimum width=2.3cm, minimum height=1.0cm] (in) at (1.2,6.55)
  {{\footnotesize\bfseries Input $X$}\\$27{\times}6{\times}256{\times}256$};
\node[enc, minimum width=2.3cm] (stem) at (1.2,5.05) {{\footnotesize\bfseries Stem}\\Conv(1,3,3), $27{\to}64$};
\draw[flow] (in) -- (stem);
\node[enc] (e1) at (4.05,5.05) {{\footnotesize\bfseries Enc 1}\\$64{\times}256^2$};
\node[enc] (e2) at (4.35,3.85) {{\footnotesize\bfseries Enc 2}\\$128{\times}128^2$};
\node[enc] (e3) at (4.65,2.65) {{\footnotesize\bfseries Enc 3}\\$256{\times}64^2$};
\node[enc] (e4) at (4.95,1.45) {{\footnotesize\bfseries Enc 4}\\$512{\times}32^2$};
\draw[flow] (stem) -- (e1);
\draw[flow] ([xshift=-0.45cm]e1.south) -- ([xshift=-0.75cm]e2.north);
\draw[flow] ([xshift=-0.45cm]e2.south) -- ([xshift=-0.75cm]e3.north);
\draw[flow] ([xshift=-0.45cm]e3.south) -- ([xshift=-0.75cm]e4.north);
\node[blk, fill=aspF, draw=aspE, minimum width=3.0cm] (aspp) at (6.6,0.25)
  {{\footnotesize\bfseries ASPP bottleneck}\\dil.\ 1/6/12 + GAP, 1024 ch};
\draw[flow] ([xshift=-0.45cm]e4.south) |- (aspp.west);
\node[dec] (d4) at (8.25,1.45) {{\footnotesize\bfseries Dec 4}\\$512{\times}32^2$};
\node[dec] (d3) at (8.55,2.65) {{\footnotesize\bfseries Dec 3}\\$256{\times}64^2$};
\node[dec] (d2) at (8.85,3.85) {{\footnotesize\bfseries Dec 2}\\$128{\times}128^2$};
\node[dec] (d1) at (9.15,5.05) {{\footnotesize\bfseries Dec 1}\\$64{\times}256^2$};
\draw[flow] (aspp.east) -| ([xshift=0.45cm]d4.south);
\draw[flow] ([xshift=0.45cm]d4.north) -- ([xshift=0.75cm]d3.south);
\draw[flow] ([xshift=0.45cm]d3.north) -- ([xshift=0.75cm]d2.south);
\draw[flow] ([xshift=0.45cm]d2.north) -- ([xshift=0.75cm]d1.south);
\foreach \a/\b in {e1/d1,e2/d2,e3/d3,e4/d4}{\draw[skip] (\a.east) -- (\b.west);}
\node[text=inkC, fill=white, inner sep=1pt] at (6.6,5.05) {skip (concat)};
\begin{scope}[shift={(10.55,1.15)}]
  \draw[fill=fusF, draw=fusE, rounded corners=3pt, line width=0.7pt] (0,0) rectangle (3.25,5.9);
  \node[ttl, align=center] at (1.625,5.45) {Global temporal\\[-1pt]fusion};
  \node[text=inkA] at (1.625,4.7) {$w=\mathrm{softmax}(\boldsymbol{\ell}+s\,\mathbf{p})$};
  \node[text=inkA] at (1.625,4.3) {$Z=\textstyle\sum_t w_t F_t$};
  \node[text=inkB] at (1.625,3.92) {7 learnable parameters};
  \def\bh{3.4}
  \foreach \i/\w/\l in {0/0.036/{$-5$},1/0.057/{$-4$},2/0.071/{$-3$},3/0.089/{$-2$},4/0.131/{$-1$},5/0.616/{$0$}}{
    \fill[fusE] (0.33+\i*0.45,0.62) rectangle ++(0.32,\w*\bh);
    \node[text=inkB] at (0.49+\i*0.45,0.42) {\l};}
  \draw[densely dashed, inkC, line width=0.55pt] (0.22,0.62+\bh/6) -- (3.05,0.62+\bh/6);
  \node[anchor=south west, text=inkC, inner sep=1pt] at (0.22,0.62+\bh/6) {uniform $1/6$};
  \node[text=inkA, anchor=south] at (2.74,0.62+0.616*\bh) {0.616};
  \node[text=inkB] at (1.625,0.15) {input day (0 = newest)};
\end{scope}
\draw[flow] (d1.east) -- node[above, text=inkB, pos=0.5] {$F_t$} (10.55,5.05);
\node[blk, fill=aspF, draw=aspE, minimum width=3.25cm] (head) at (12.175,-0.25)
  {{\footnotesize\bfseries 2D head}\\Conv, BN, GELU\\Conv, sigmoid};
\node[blk, fill=gry, draw=inkC, minimum width=3.25cm] (out) at (12.175,-1.85)
  {{\footnotesize\bfseries Output $\hat{Y}$}\\$1{\times}256{\times}256$\\new-BA probability};
\draw[flow] (12.175,1.15) -- (head.north);
\draw[flow] (head) -- (out);
\begin{scope}[shift={(0.0,-2.15)}]
  \node[ttl, anchor=west] at (0,1.95) {Input channels};
  \foreach \y/\c/\l in {1.5/encE/{8 VIIRS (I1 to I5, M11, night I4, I5)}, 1.05/decE/{14 FirePred (vegetation, weather, terrain)}, 0.6/inkC/{4 GFS forecast (set to 0)}, 0.15/aspE/{1 prior burned-area mask}}{
    \fill[\c!60] (0.02,\y-0.15) rectangle (0.32,\y+0.15);
    \node[anchor=west, text=inkB] at (0.4,\y) {\l};}
\end{scope}
\node[anchor=north west, align=left, text=inkB, text width=4.45cm] at (5.65,-0.45)
 {\textbf{\textcolor{inkA}{Every stage:}} ResBlock: Conv(1,3,3), BN, GELU, Conv(1,3,3), BN, SE ($r{=}8$), residual add, GELU. Spatial kernels preserve all 6 observations.\\[3pt]
  \textbf{\textcolor{inkA}{Ablation configurations:}} TS2 = mean of 2 days; UNIFORM = fixed $w_t{=}1/6$; ENV-0 also zeroes ch.\ 8 to 25.};
\end{tikzpicture}}}
		\caption{PyroSTEF architecture. The 27-channel, six-day input passes through a spatial SE U-Net whose kernels never span time, so the decoder returns one feature map $F_t$ per day. A globally shared softmax mixture combines these maps. The bars show the mean learned weights over five seeds against uniform $1/6$. A 2D head then predicts the next-step BA increment of Equation~\eqref{eq:target}. Dashed arrows denote encoder-decoder skip connections. The ablation configurations vary the temporal aggregation operator, input history length (TS2), or environmental channel masking (ENV-0).}\label{fig:architecture}
	\end{figure}
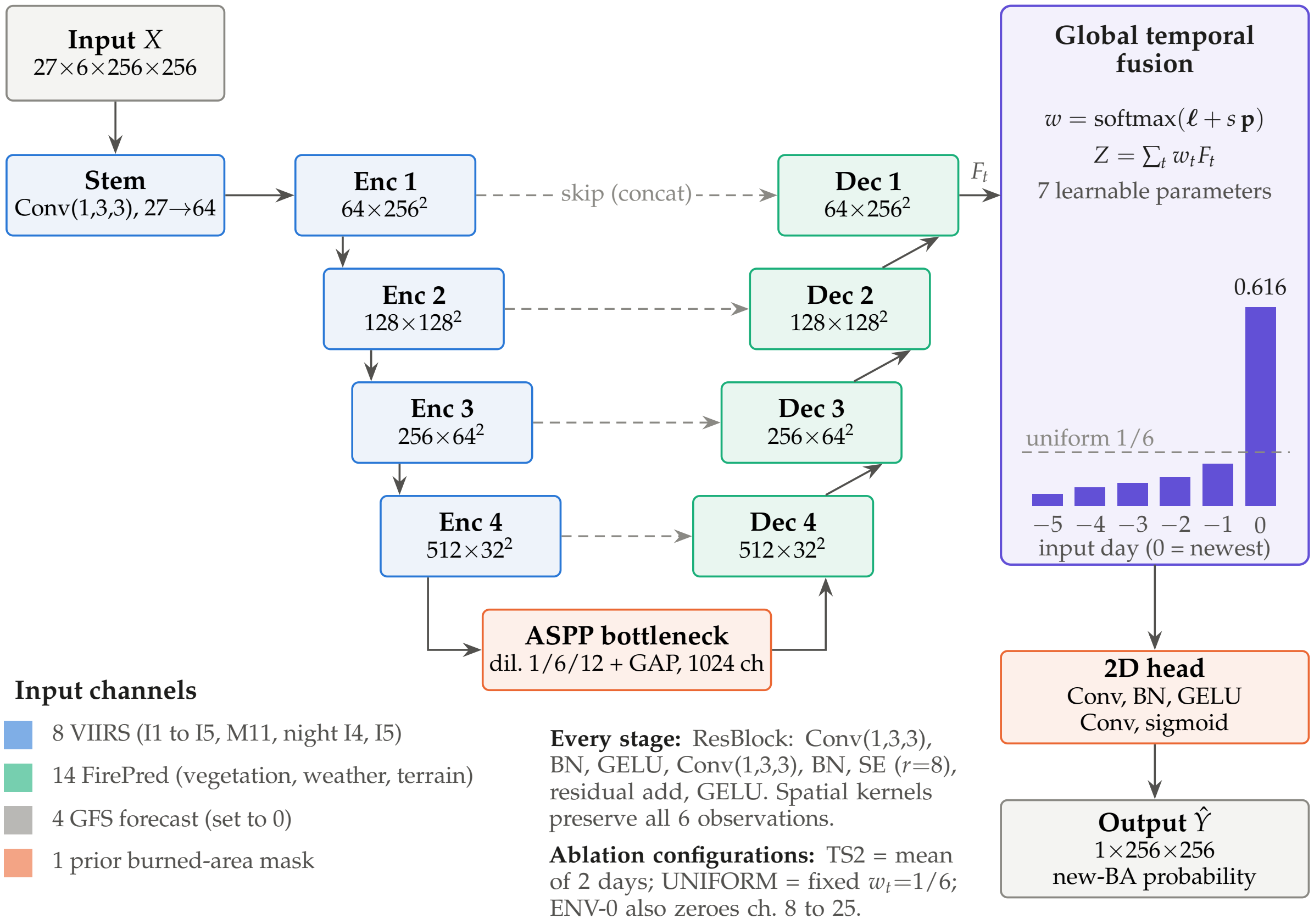

	The weights are \emph{global}: they do not vary with the event, image content, feature channel or spatial pixel. They therefore act as a learned, dataset-level prior over ordered observations rather than as sample-specific attention. Moreover, because the logits are unconstrained, the additive prior can be absorbed into an effective logit vector. Equation~\eqref{eq:weights} therefore does not mathematically compel more recent observations to receive greater weight. The preference for recent frames observed in this study is a learned outcome, examined in Section~\ref{sec:weights}, rather than an architectural guarantee. Figure~\ref{fig:architecture} illustrates the complete architecture.
	
	\unskip
	
	\subsection{Loss function}
	Positive progression-target pixels occupy only a small fraction of most 256$\times$256 crops. The model minimizes a weighted sum of Dice, focal and weighted binary cross-entropy (BCE) losses, a composite previously adopted by SpaSE-UNet3D for this benchmark (see Section~\ref{sec:spatial}):
	\begin{equation}\label{eq:loss}
		\mathcal L=0.5\,\mathcal L_{\mathrm{Dice}} +0.3\,\mathcal L_{\mathrm{Focal}}(\alpha=0.85,\gamma=3) +0.2\,\mathcal L_{\mathrm{WBCE}}(w_+).
	\end{equation}
	Dice provides a soft overlap objective, focal loss attenuates the influence of easy negatives, and weighted BCE emphasizes the relatively rare positive progression-target pixels \cite{milletari2016vnet,lin2017focal}. In the reported setup, the class weight computed from the matched training population is $w_+=112.8782$. The matched target windows, loss, and spatial backbone are held constant across the four primary configurations, with history length, temporal aggregation, or input masking varied as specified below.
	
	\subsection{Ablation models}\label{sec:ablation}
	Four configurations provide complementary evidence. E1 is the proposed six-observation learned temporal fusion with auxiliary covariates. ENV-0 preserves the same six-observation learned fusion but zeroes model channels 8 to 25, of which channels 22 to 25 are zero in every configuration. It therefore retains only the eight VIIRS channels and the BA-history channel. TS2 applies the same spatial network with a two-observation arithmetic temporal mean, following the mean-pooling design described in Section~\ref{sec:spatial}. UNIFORM retains the six-observation E1 network and training configuration but fixes $\boldsymbol{\ell}=0$ and $s=0$ with gradients disabled. It thus enforces $w_t=1/6$ exactly throughout training. Each contrast addresses a distinct question. E1 versus ENV-0 tests the joint contribution of the environmental channels, and E1 versus TS2 varies history length and temporal operator together. E1 versus UNIFORM compares learned and frozen fusion while holding history length and input content constant. Table~\ref{tab:arms} summarizes the four configurations.
	
	As external baselines, we retrained the five TS-SatFire progression configurations on the same aligned inputs, windows and splits \cite{cicek20163dunet,oktay2018attention,hatamizadeh2022unetr,hatamizadeh2022swinunetr}. These comprise six-day U-Net-3D, SwinUNETR-3D, UNETR-3D and Attention U-Net-3D, together with a two-day SwinUNETR-3D. All were scored with the same evaluation code and validation-only threshold selection. All five configurations use the same five seeds $\{7,17,29,42,101\}$. Training follows a standardized configuration informed by TS-SatFire \cite{zhao2025tssatfire}, with a weighted Dice and cross-entropy loss. Optimization uses Adam at a learning rate of $10^{-3}$, batch size 8, and 60 epochs. The reference paper uses architecture-dependent batch sizes and a different loss and learning rate for Attention U-Net-3D; our retraining therefore constitutes a protocol-matched comparison, not an exact reproduction of all original hyperparameters.
	
	\begin{table}[H]
		\caption{Primary experimental configurations. Forecast-oriented channels 22 to 25 are zero-masked in every configuration.}\label{tab:arms}
		\centering\small
		\begin{tabularx}{\textwidth}{l c X X}
			\toprule
			\textbf{Configuration} & \textbf{$T$} & \textbf{Temporal aggregation} & \textbf{Effective input content}\\
			\midrule
			PyroSTEF (E1) & 6 & Learned global soft mixture, Equation~\eqref{eq:weights} & VIIRS, environmental context and BA history\\
			ENV-0 & 6 & Same learned mixture & VIIRS and BA history only\\
			TS2 (SpaSE-style) & 2 & Arithmetic mean & VIIRS, environmental context and BA history\\
			UNIFORM & 6 & Frozen weights $1/6$ & VIIRS, environmental context and BA history\\
			\bottomrule
		\end{tabularx}
	\end{table}
	\unskip
	
	\section{Experimental Protocol}\label{sec:protocol}
	\subsection{Aligned preprocessing and training}\label{sec:preprocessing}
	The four primary configurations are evaluated over five seeds $\{7,17,29,42,101\}$. The released VIIRS rasters use geographic coordinates (EPSG:4326), with grid spacing of approximately $0.003369^{\circ}$ and typical dimensions of 595$\times$596 pixels. The nominal resolution is 375 m; the ground dimensions of geographic-coordinate pixels vary with latitude. The VIIRS grid serves as the spatial reference. FirePred rasters are aligned to this grid before cropping; four training fires required reprojection from a coarser grid ($0.004492^{\circ}$). Reprojection uses Rasterio, with bilinear interpolation for numerical variables (including angular variables), nearest-neighbor interpolation for land cover, and zero as the destination NoData fill. FirePred NaNs are replaced by raw zeros before reprojection and normalization.
	
	VIIRS observations are standardized using the fixed per-band statistics of the TS-SatFire implementation. Missing spectral pixel values are replaced by zero after standardization, while a missing nighttime raster is represented by raw zeros before standardization. FirePred statistics are computed on 1523 unique fire-days from the 82 training fires and reused for validation and testing. For channel $c$, the FirePred transformation is
	\begin{equation}\label{eq:firepred_norm}
		\widetilde{x}_c=\operatorname{clip}\left(\frac{x_c-\mu_c}{\max(\sigma_c,0.1)},-5,5\right),
	\end{equation}
	where $\mu_c$ and $\sigma_c$ are the training-derived channel mean and standard deviation. The lower bound stabilizes normalization for low-variance variables but compresses the variation of specific humidity (training standard deviation 0.00224). Land-cover classes are represented by their integer identifiers (1 to 17), standardized as a single numerical channel rather than one-hot encoded. Directional variables are standardized linearly rather than encoded as sine and cosine. The binary BA-history mask is not normalized. Four standardized forecast channels are set to zero in all four primary configurations; ENV-0 also masks the remaining 14 environmental channels.
	
	A shared 256$\times$256 center crop is extracted on the VIIRS grid, with the same spatial coordinates for all observations and modalities within each fire. Historical windows contain the last $T$ available observations before the target observation, advancing by one observation; TS2 uses the last two observations of the matched six-observation window. The target observation is excluded from input features. Calendar continuity is not required: 42 of the 561 test windows contain a two-day observation gap. The target is constructed according to Equation~\eqref{eq:target}. Training uses horizontal and vertical flips and rotations by multiples of $90^{\circ}$, with directional values remapped during augmentation. No test-time augmentation is applied to the four primary configurations. The source code and experimental protocol are available in the project repository \cite{projectrepo2026}.

	The four PyroSTEF configurations are trained for 60 epochs with a batch size of 8 and 256$\times$256 spatial crops. Optimization uses AdamW \cite{loshchilov2019adamw} with a learning rate of $5\times10^{-4}$ and a weight decay of $10^{-4}$. The OneCycle schedule \cite{smith2019superconvergence} uses $\mathtt{pct\_start}=0.1$ with cosine annealing, together with automatic mixed precision and gradient clipping at norm 1.0. Training targets follow Equation~\eqref{eq:target}, and checkpoints are selected by validation F1 at a fixed threshold of 0.5. A decision threshold is then chosen for each trained model. A grid of 99 thresholds from 0.01 to 0.99 is evaluated on validation probabilities, and the value with the highest validation F1 is fixed before test evaluation. No threshold is optimized on test predictions. Table~\ref{tab:implementation} consolidates the principal settings for the four PyroSTEF configurations.
	
	A tuned threshold is used because F1 requires a binary map, and the F1-optimal cut-off depends on each model's score distribution and on class balance \cite{lipton2014f1}. Given the class imbalance and potentially different score distributions across models, a common fixed threshold of 0.5 may favor some configurations. The procedure follows the validation-only sweep of SpaSE-UNet3D, whereas the TS-SatFire reference implementation applies a fixed threshold of 0.5. We extend SpaSE's progression grid, which spans 0.05 to 0.75, to the range 0.01 to 0.99, because all five SpaSE progression runs selected its upper limit of 0.75 \cite{mavros2026spase}. The selected thresholds range from 0.60 to 0.93 for E1, 0.67 to 0.96 for ENV-0, 0.65 to 0.94 for TS2 and 0.93 to 0.97 for UNIFORM.
	
	\begin{table}[H]
		\caption{Implementation and evaluation settings for the four primary configurations. The external TS-SatFire architectures use the standardized baseline training configuration described in Section~\ref{sec:ablation}.}\label{tab:implementation}
		\centering\small
		\begin{tabularx}{\textwidth}{l X}
			\toprule
			\textbf{Setting} & \textbf{Value}\\
			\midrule
			Input shape & $27\times T\times256\times256$; $T=6$ (E1, ENV-0, UNIFORM), $T=2$ (TS2)\\
			Random seeds & 7, 17, 29, 42, 101\\
			Training budget & 60 epochs; batch size 8\\
			Optimizer & AdamW; learning rate $5\times10^{-4}$; weight decay $10^{-4}$\\
			Learning rate schedule & OneCycle; $\mathtt{pct\_start}=0.1$; cosine annealing\\
			Numerical training settings & FP16 automatic mixed precision; gradient clipping at norm 1.0\\
			Objective & Dice (0.5), focal (0.3), weighted BCE (0.2); $\alpha=0.85$, $\gamma=3$, $w_+=112.8782$\\
			Checkpoint selection & Validation F1 at threshold 0.5\\
			Decision threshold & Validation F1 maximization; 0.01 to 0.99 in steps of 0.01\\
			Test-time augmentation & None\\
			Test uncertainty & Five-seed sample SD; 2000-replicate fire-cluster bootstrap\\
			\bottomrule
		\end{tabularx}
	\end{table}
	\unskip
	
	\subsection{Initialization pairing and control validity}
	To separate the ability to learn temporal fusion from differences in backbone initialization, four E1/UNIFORM seed pairs (7, 17, 29 and 101) share the same exported initial backbone weights. The E1 versus UNIFORM comparison for seed 42 is not initialization-paired and is included only in the five-seed contrast. A separate forward-equivalence test confirms that, given identical spatial weights, the UNIFORM operator reproduces the output of explicit arithmetic mean pooling. This pairing controls for differences in initial backbone weights, network depth, spatial kernels, and output-head geometry when comparing the learned and frozen operators.
	
	\subsection{Evaluation measures and uncertainty}\label{sec:evaluation}
	For each test window and pixel, thresholded predictions yield true-positive (TP), false-positive (FP) and false-negative (FN) counts. Pixel-level micro-averaged precision, recall, F1, and intersection over union (IoU) pool these counts across all eligible windows and events:
	\begin{align}\label{eq:metrics}
		P&=\frac{TP}{TP+FP},\quad R=\frac{TP}{TP+FN},\\
		F1_{\mathrm{micro}}&=\frac{2TP}{2TP+FP+FN},\quad IoU_{\mathrm{micro}}=\frac{TP}{TP+FP+FN}.
	\end{align}
	Per-fire F1 is computed independently for each of the 21 contributing events, and macro-F1 is its unweighted arithmetic mean. For numerical stability, the evaluation code adds $\epsilon=10^{-8}$ to every denominator in Equations~(7) and~(8). A fire with an empty target and an empty prediction therefore receives a per-fire F1 of zero rather than a perfect score. Unless otherwise specified, reported means and sample standard deviations (SD) are computed across five independent training seeds. Fire-sampling uncertainty is estimated with a 2000-replicate fire-cluster bootstrap \cite{field2007clusterboot}. In each replicate, 21 test fires are sampled with replacement from the primary population. For each trained seed, TP, FP, and FN are summed over all eligible windows of the sampled fires. Repeated fires contribute according to their multiplicities. Micro-F1 is recomputed as $2TP/(2TP+FP+FN+10^{-8})$. The replicate statistic is the arithmetic mean of these seed-specific scores. Training seeds are held fixed rather than resampled. For each contrast, both configurations and all included seeds use the same sampled fires, and the seed-specific differences are averaged. The initialization-paired E1 versus UNIFORM contrast uses seeds 7, 17, 29, and 101; the separate five-seed contrast also includes seed 42. E1 versus ENV-0 and E1 versus TS2 share seed identifiers but are not initialization-paired. A single NumPy \texttt{default\_rng(0)} generator is consumed sequentially across bootstrap calls, with independent fire draws between calls. The 95\% confidence intervals are the 2.5th and 97.5th percentiles of the replicate statistics (linear quantile interpolation). The intervals describe fire-sampling uncertainty conditional on the trained models and the available benchmark events; between-training-seed variability is summarized separately by sample SD.
	
	\subsection{Relation to previously published progression numbers}\label{sec:relation}
	Published TS-SatFire and SpaSE results are reported as context and lie outside the protocol-matched comparison. TS-SatFire averages scores per frame and per fire, whereas SpaSE and this study pool pixel-level counts. Crop placement, label rules, eligibility and threshold selection also differ. The TS-SatFire reference code applies a fixed threshold of 0.5, whereas SpaSE and this study select thresholds on validation data (see Section~\ref{sec:preprocessing}). For the same pooled TP, FP, and FN counts, the metric definitions satisfy $IoU=F1/(2-F1)$ when the numerical stabilizer is omitted. This identity need not hold after averaging per-frame or per-fire scores, as in the published TS-SatFire results (Table~\ref{tab:published}). Improvement claims in this study therefore rest on baselines evaluated under the same aligned protocol, rather than on differences between scores reported in separate papers.
	
	\section{Results}\label{sec:results}
	\subsection{Published benchmark reference results}\label{sec:published}
\begin{figure}[H]
		\centering\includegraphics{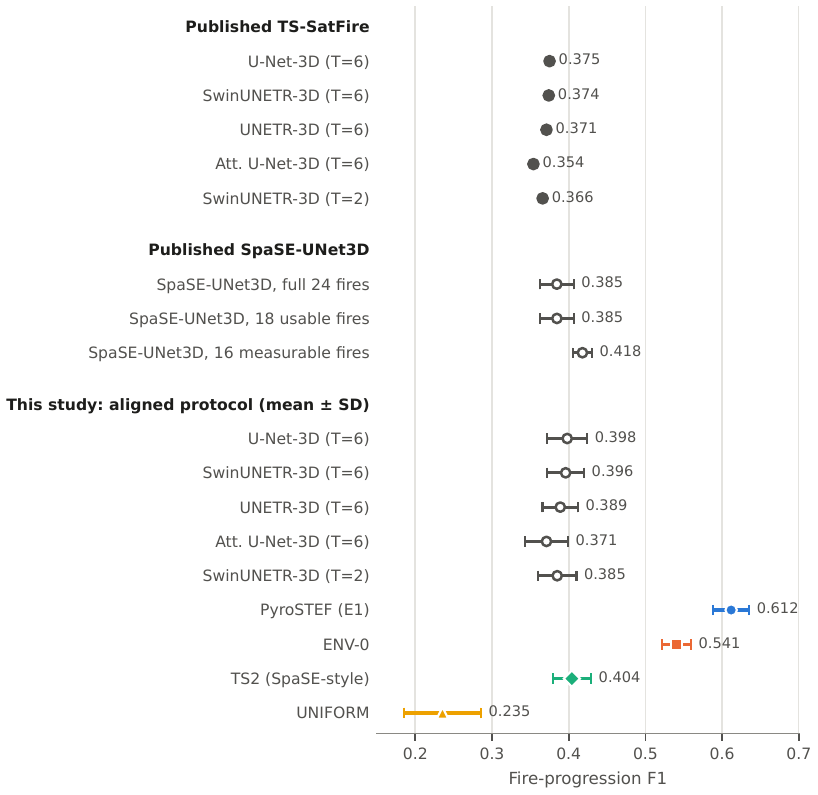}
		\caption{Fire-progression F1 grouped by evaluation protocol: published TS-SatFire results, published SpaSE-UNet3D results and the configurations evaluated in this study under the aligned protocol (mean $\pm$ SD across seeds). Only values within the last group share a protocol (Section~\ref{sec:relation}).}\label{fig:published_context}
	\end{figure}

	Table~\ref{tab:published} lists the progression results reported in the two source papers. As explained in Section~\ref{sec:relation}, these follow evaluation conventions that differ from those of the matched results in Table~\ref{tab:main}. Figure~\ref{fig:published_context} presents both groups side by side.
	\begin{table}[H]
		\caption{Published progression results from TS-SatFire \cite{zhao2025tssatfire} and SpaSE-UNet3D \cite{mavros2026spase}, each under its own evaluation protocol.}\label{tab:published}
		\centering\small
		\begin{tabularx}{\textwidth}{X c c c}
			\toprule
			\textbf{Published source / model} & \textbf{Input days} & \textbf{F1} & \textbf{IoU}\\
			\midrule
			TS-SatFire U-Net-3D & 6 & 0.375 & 0.338\\
			TS-SatFire SwinUNETR-3D & 6 & 0.374 & 0.331\\
			TS-SatFire UNETR-3D & 6 & 0.371 & 0.336\\
			TS-SatFire Attention U-Net-3D & 6 & 0.354 & 0.312\\
			TS-SatFire SwinUNETR-3D & 2 & 0.366 & 0.321\\
			\midrule
			SpaSE-UNet3D, full 24-fire roster & 2 & $0.385\pm0.022$ & $0.238\pm0.017$\\
			SpaSE-UNet3D, 18 usable fires & 2 & $0.385\pm0.022$ & $0.238\pm0.017$\\
			SpaSE-UNet3D, 16 measurable fires & 2 & $0.418\pm0.012$ & $0.264\pm0.010$\\
			\bottomrule
		\end{tabularx}
	\end{table}
	\unskip
	
	\unskip
	
	\subsection{Primary matched-population comparison}
\begin{figure}[H]
		\centering\includegraphics{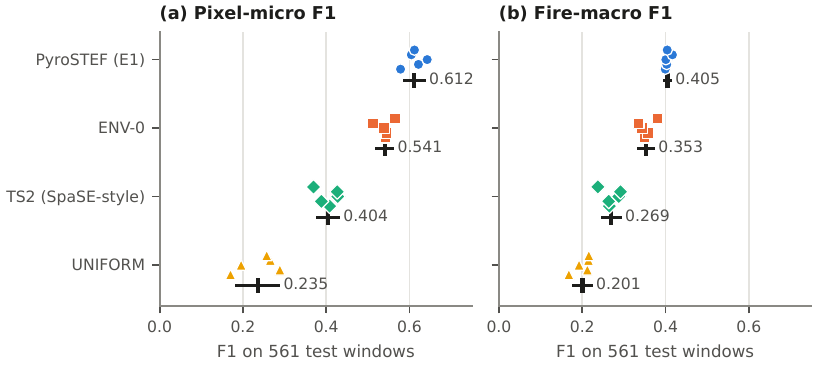}
		\caption{Per-seed test F1 for the four PyroSTEF configurations: (\textbf{a}) pixel-level micro-F1 and (\textbf{b}) unweighted fire-level macro-F1 over the 21 fires. Markers denote individual seeds, and black bars give the mean $\pm$ sample SD. The large gap between micro- and macro-F1 for E1 reflects between-fire heterogeneity and the differing weight of large and small progression targets.}\label{fig:micro_macro}
	\end{figure}

\begin{figure}[H]
		\centering\includegraphics{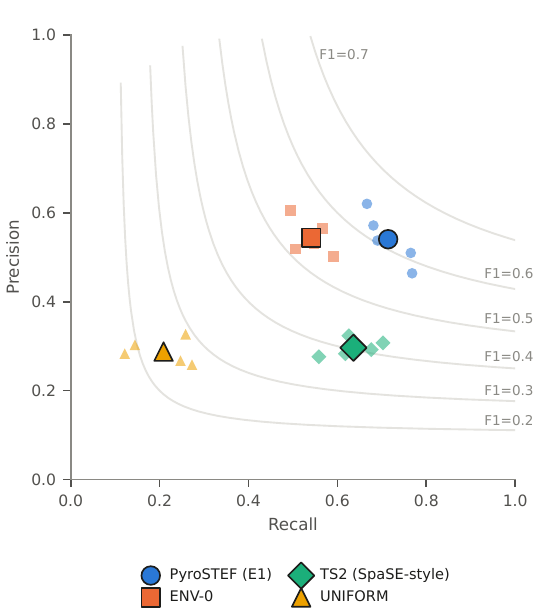}
		\caption{Precision-recall operating points at the validation-selected thresholds on the 561-window test population. Small markers are individual seeds, large outlined markers are five-seed means, and grey curves are F1 isolines. Removing environmental inputs (ENV-0) mainly lowers recall at similar precision. TS2 has higher recall than ENV-0 but lower precision, whereas UNIFORM has low recall.}\label{fig:prec_rec}
	\end{figure}

	Table~\ref{tab:main} summarizes all nine configurations on the 561-window test population. PyroSTEF (E1) attains a micro-F1 of $0.612\pm0.023$ and a micro-IoU of $0.441\pm0.024$. ENV-0 reaches $0.541\pm0.019$, TS2 $0.404\pm0.025$ and UNIFORM $0.235\pm0.050$. The five TS-SatFire architectures retrained under the same protocol range from $0.371\pm0.028$ (Attention U-Net-3D) to $0.398\pm0.026$ (six-day U-Net-3D). Together with TS2, they exhibit comparable mean micro-F1 values between 0.37 and 0.41. At the fire level, the retrained architectures reach macro-F1 values of 0.246 to 0.267, against 0.405 for PyroSTEF. They also combine lower precision (0.298 to 0.325) with lower recall (0.491 to 0.532) than PyroSTEF (0.541 and 0.714). Figure~\ref{fig:micro_macro} shows the per-seed micro- and macro-F1 of the four PyroSTEF configurations, and Figure~\ref{fig:prec_rec} shows their precision-recall operating points.
	
	E1 exceeds TS2 by $0.208\pm0.032$ in micro-F1 (fire-bootstrap 95\% CI [0.164, 0.241]; Table~\ref{tab:contrasts}), a contrast that varies history length and temporal operator jointly. It also exceeds the best TS-SatFire architecture by 0.214, a difference of means for which no paired interval is available. Two further observations follow. First, every retrained TS-SatFire architecture scores numerically above its published value (Table~\ref{tab:published}), although the protocols differ. Second, the six-observation SwinUNETR-3D exceeds its two-observation variant by 0.011 in micro-F1, a difference smaller than the reported seed SDs. Together with the nonmonotonic window-length results in TS-SatFire, this suggests that longer histories do not consistently improve progression forecasts.
	
	\begin{table}[H]
		\caption{Results on 561 test windows from 21 BA-valid 2021 fires under the aligned protocol (mean $\pm$ sample SD across five training seeds). The lower block lists the five TS-SatFire architectures retrained and scored under the same protocol. Best values are in bold, and the strongest baseline is TS2. Published values are given in Table~\ref{tab:published}.}\label{tab:main}
		\centering\scriptsize
		\begin{tabularx}{\textwidth}{X c c c c c c}
			\toprule
			\textbf{Configuration} & \textbf{Days} & \textbf{Micro-F1} & \textbf{Micro-IoU} & \textbf{Macro-F1} & \textbf{Precision} & \textbf{Recall}\\
			\midrule
			\multicolumn{7}{l}{\emph{PyroSTEF configurations (five seeds)}}\\
			\textbf{PyroSTEF (E1)} & 6 & $\mathbf{0.612\pm0.023}$ & $\mathbf{0.441\pm0.024}$ & $\mathbf{0.405\pm0.007}$ & $0.541\pm0.059$ & $\mathbf{0.714\pm0.049}$\\
			ENV-0 & 6 & $0.541\pm0.019$ & $0.371\pm0.018$ & $0.353\pm0.017$ & $\mathbf{0.544\pm0.041}$ & $0.541\pm0.041$\\
			TS2 (SpaSE-style) & 2 & $0.404\pm0.025$ & $0.253\pm0.020$ & $0.269\pm0.022$ & $0.297\pm0.019$ & $0.636\pm0.056$\\
			UNIFORM & 6 & $0.235\pm0.050$ & $0.134\pm0.032$ & $0.201\pm0.021$ & $0.288\pm0.028$ & $0.209\pm0.070$\\
			\midrule
			\multicolumn{7}{l}{\emph{TS-SatFire architectures retrained under the aligned protocol}}\\
			U-Net-3D & 6 & $0.398\pm0.026$ & $0.248\pm0.020$ & $0.267\pm0.023$ & $0.318\pm0.029$ & $0.532\pm0.047$\\
			SwinUNETR-3D & 6 & $0.396\pm0.024$ & $0.247\pm0.019$ & $0.264\pm0.021$ & $0.325\pm0.027$ & $0.506\pm0.044$\\
			UNETR-3D & 6 & $0.389\pm0.023$ & $0.241\pm0.018$ & $0.258\pm0.022$ & $0.309\pm0.026$ & $0.525\pm0.046$\\
			Attention U-Net-3D & 6 & $0.371\pm0.028$ & $0.228\pm0.021$ & $0.246\pm0.025$ & $0.298\pm0.031$ & $0.491\pm0.051$\\
			SwinUNETR-3D & 2 & $0.385\pm0.025$ & $0.238\pm0.019$ & $0.256\pm0.023$ & $0.302\pm0.028$ & $0.531\pm0.048$\\
			\bottomrule
		\end{tabularx}
		\tablefooter{Fire-cluster bootstrap 95\% CIs for seed-mean micro-F1: PyroSTEF (E1) [0.500, 0.681]; ENV-0 [0.468, 0.587]; TS2 [0.335, 0.448]; UNIFORM [0.187, 0.285]. ENV-0 is an ablation of E1, not a baseline.}
	\end{table}
	\unskip
	
	\unskip
	
	\unskip
	
	\subsection{Learned temporal aggregation versus frozen uniform averaging}
\begin{figure}[H]
		\centering\includegraphics{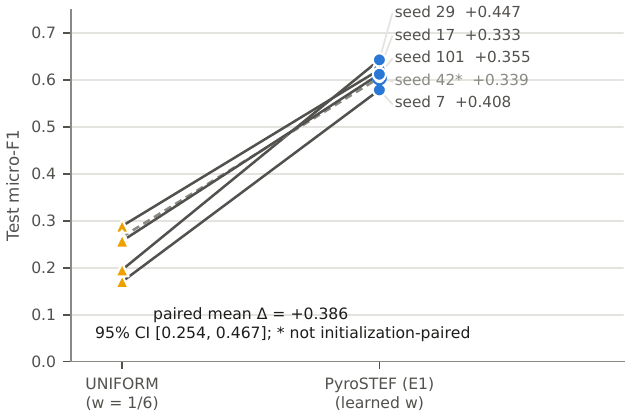}
		\caption{Seed-wise test micro-F1 for UNIFORM and PyroSTEF (E1). Solid lines join the four initialization-paired seeds. The dashed line, hollow marker and asterisk denote seed 42, which is not initialization-paired and is excluded from the paired estimate. Labels give the per-seed gain.}\label{fig:paired}
	\end{figure}

\begin{figure}[H]
		\centering\includegraphics{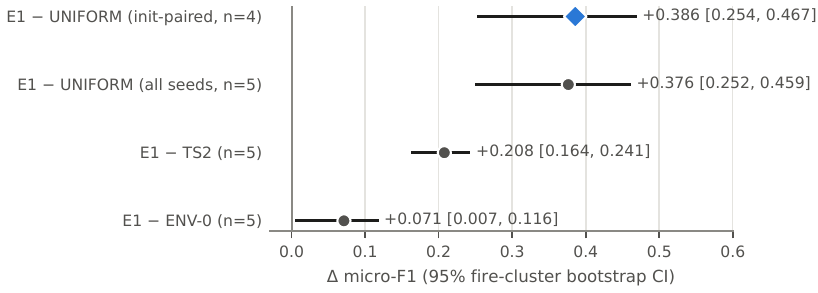}
		\caption{Micro-F1 contrasts against PyroSTEF (E1) with fire-cluster bootstrap 95\% intervals, as in Table~\ref{tab:contrasts}. Only the four-seed E1 $-$ UNIFORM contrast is initialization-paired. The five-seed E1 versus UNIFORM contrast includes seed 42, and the TS2 and ENV-0 contrasts vary history length and aggregation or input content, respectively.}\label{fig:contrast_forest}
	\end{figure}

	The effect of temporal aggregation is evident in the matched-population results: uniform pooling yields micro-F1 of 0.404 with two observations and 0.235 with six, whereas learned six-observation fusion reaches 0.612. The E1 versus UNIFORM contrast isolates learned aggregation under the same six-observation history, feature channels, backbone and training configuration. On the four initialization-paired seeds, learning the temporal weights improves micro-F1 by $0.386\pm0.052$ (fire-cluster bootstrap 95\% CI [0.254, 0.467]; Table~\ref{tab:contrasts}). Every paired difference is positive (Figure~\ref{fig:paired}). Seed 42 also shows a positive difference of 0.339 but is not initialization-paired. Figure~\ref{fig:contrast_forest} summarizes all four contrasts.
	
	\begin{table}[H]
		\caption{Micro-F1 contrasts against PyroSTEF (E1) on the 561-window test population, with 95\% fire-cluster bootstrap confidence intervals. The first row uses the four fully initialization-paired seeds; the second also includes seed 42, which is not initialization-paired. The ENV-0 and TS2 contrasts vary input content or both history length and temporal aggregation, respectively.}\label{tab:contrasts}
		\centering\small
		\begin{tabularx}{\textwidth}{X c c l}
			\toprule
			\textbf{Contrast} & \textbf{Seeds} & \textbf{$\Delta$F1 mean $\pm$ SD} & \textbf{95\% fire-bootstrap CI}\\
			\midrule
			E1 $-$ UNIFORM (initialization-paired) & 4 & $+0.386\pm0.052$ & [0.254, 0.467]\\
			E1 $-$ UNIFORM (all five seeds) & 5 & $+0.376\pm0.049$ & [0.252, 0.459]\\
			E1 $-$ ENV-0 & 5 & $+0.071\pm0.029$ & [0.007, 0.116]\\
			E1 $-$ TS2 & 5 & $+0.208\pm0.032$ & [0.164, 0.241]\\
			\bottomrule
		\end{tabularx}
		\tablefooter{Initialization-paired seeds: 7, 17, 29 and 101. Seed 42 is not initialization-paired. Intervals resample fires within the fixed test population.}
	\end{table}
	\unskip
	
	\unskip
	
	\unskip
	
	\subsection{Learned distribution of historical importance}\label{sec:weights}
\begin{figure}[H]
		\centering\includegraphics{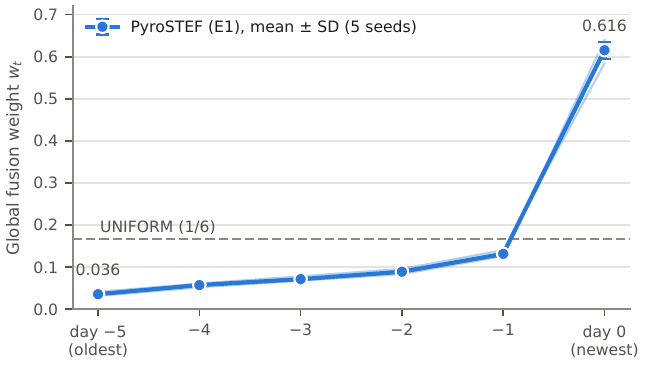}
		\caption{Learned global fusion weights. Thin lines show the five seeds, the thick line shows the mean $\pm$ sample SD, and the dashed line marks uniform $1/6$ weighting. Frames are ordered from the oldest observation (day $-5$) to the most recent (day $0$). The same weights apply to every fire and every pixel.}\label{fig:weights}
	\end{figure}

	Figure~\ref{fig:weights} presents the six learned coefficients of the five E1 models in chronological order. The newest frame receives a mean weight of 0.616, ranging from 0.584 to 0.640 across seeds. The five older frames share the remainder, with the oldest averaging 0.036. UNIFORM keeps $1/6$ for every frame by construction. The mean profile rises monotonically toward the newest observation. Because the parameterization does not impose monotonicity, this profile is a learned outcome rather than a built-in recency constraint. The weights are, moreover, shared by all fires and pixels.
	
	\unskip
	
	\subsection{Contribution of combined environmental context}
	Zeroing the 14 varying environmental channels (channels 8 to 21) lowers mean micro-F1 from 0.612 to 0.541; the four GFS channels are zero in every configuration. Across the five matched seed identifiers, the mean difference is $0.071\pm0.029$ (fire-bootstrap 95\% CI [0.007, 0.116]). Within this matched configuration, the environmental covariates therefore contribute information beyond the VIIRS bands and the BA history. Separating the individual contributions of wind, terrain, vegetation, precipitation and drought is a natural extension of this joint ablation.
	
	\subsection{Fire heterogeneity and sensitivity populations}
	Micro-averaged F1 pools all pixels and therefore emphasizes fires with many positive or predicted-positive pixels. The same E1 predictions yield an unweighted per-fire macro-F1 of $0.405\pm0.007$, well below the micro-F1 of $0.612$. Several BA-sparse events have very low per-fire F1, and two events have no positive target pixels in their eligible windows. Under the zero-count convention of Section~\ref{sec:evaluation}, an empty target paired with an empty prediction does not receive a perfect score. Restricting evaluation to the 19 fires with positive targets (559 windows) raises macro-F1 to $0.447\pm0.008$. Micro-F1 remains $0.612\pm0.023$ at the reported precision. The two excluded fires contribute zero per-fire F1 and negligible false-positive counts. This sensitivity calculation complements the primary 21-fire evaluation.
	
\begin{figure}[H]
		\centering\includegraphics{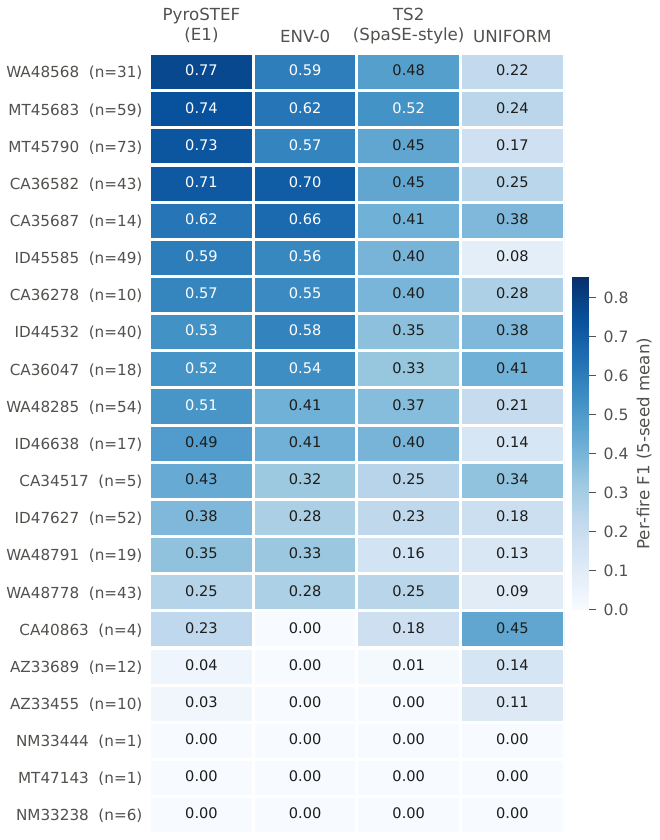}
		\caption{Per-fire test F1 (five-seed mean) for the 21 BA-valid fires and the four PyroSTEF configurations, sorted by E1 F1. Row labels give the abbreviated event identifier and the number of test windows. Every arm scores zero on the bottom three fires, two of which have no target pixels while the third has two.}\label{fig:perfire}
	\end{figure}

\begin{figure}[H]
		\centering\includegraphics{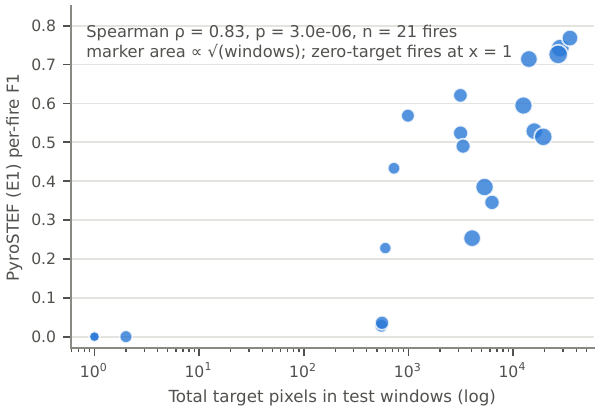}
		\caption{Per-fire F1 of PyroSTEF (E1) against the total number of target pixels in each fire's test windows, on a logarithmic scale. Marker area scales with the square root of the window count. Fires with no target pixels are drawn at $x=1$.}\label{fig:firesize}
	\end{figure}

	Figure~\ref{fig:perfire} disaggregates the result by fire. E1 exceeds TS2 on 18 of the 21 fires. On the remaining three, every configuration scores zero; two of these fires have no target pixels, and the third has two. E1 also exceeds UNIFORM on 15 fires and ENV-0 on 14. Performance nevertheless varies across individual fire events. UNIFORM scores higher on two small Arizona events and one small California event, where all arms remain below 0.46. ENV-0 scores higher on four fires, consistent with the heterogeneous value of environmental context discussed in Section~\ref{sec:discussion}. Per-fire E1 skill is strongly associated with the amount of progression signal. The Spearman correlation between per-fire F1 and the total number of target pixels is $\rho=0.83$ ($p=3\times10^{-6}$, $n=21$; Figure~\ref{fig:firesize}). The association is descriptive only, because target size, crop coverage and fire behavior are confounded in this sample.
	
	\unskip
	
	\unskip
	
\begin{figure}[H]
		\centering\includegraphics{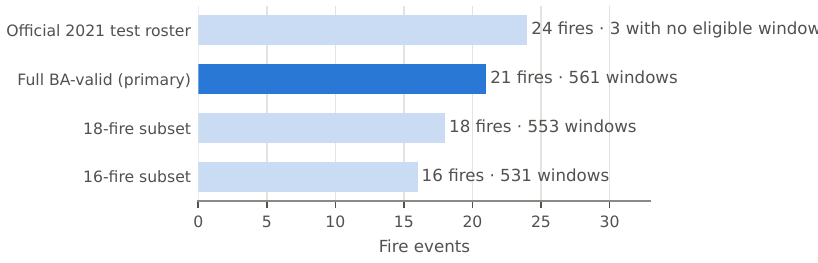}
		\caption{Test-population accounting from the official 24-fire roster to the 21-fire BA-valid primary population and the 18-fire and 16-fire sensitivity subsets. Only events with eligible windows contribute prediction counts.}\label{fig:pop_flow}
	\end{figure}

	On the 18-fire subset, E1 attains a micro-F1 of $0.616\pm0.022$ and a macro-F1 of $0.472\pm0.008$. On the 16-fire subset, the corresponding values are $0.627\pm0.018$ and $0.527\pm0.008$ (Table~\ref{tab:subsets}). Figure~\ref{fig:pop_flow} traces how each population is derived. The subsets exclude some windows or events from the primary population, so their higher scores describe only those restricted populations. The 21-fire population therefore remains the primary comparison.
	
	\begin{table}[H]
		\caption{PyroSTEF (E1) sensitivity to the evaluation population (five-seed mean $\pm$ sample SD). The positive-target row excludes the two fires without target pixels.}\label{tab:subsets}
		\centering\small
		\begin{tabularx}{\textwidth}{X r r c c}
			\toprule
			\textbf{Population} & \textbf{Fires} & \textbf{Windows} & \textbf{Micro-F1} & \textbf{Macro-F1}\\
			\midrule
			Full BA-valid (primary) & 21 & 561 & $0.612\pm0.023$ & $0.405\pm0.007$\\
			18-fire subset & 18 & 553 & $0.616\pm0.022$ & $0.472\pm0.008$\\
			16-fire subset & 16 & 531 & $0.627\pm0.018$ & $0.527\pm0.008$\\
			Positive-target fires only & 19 & 559 & $0.612\pm0.023$ & $0.447\pm0.008$\\
			\bottomrule
		\end{tabularx}
	\end{table}
	\unskip
	
	\unskip
	
	\subsection{Qualitative progression examples}
\begin{figure}[H]
		\centering\includegraphics[width=\linewidth]{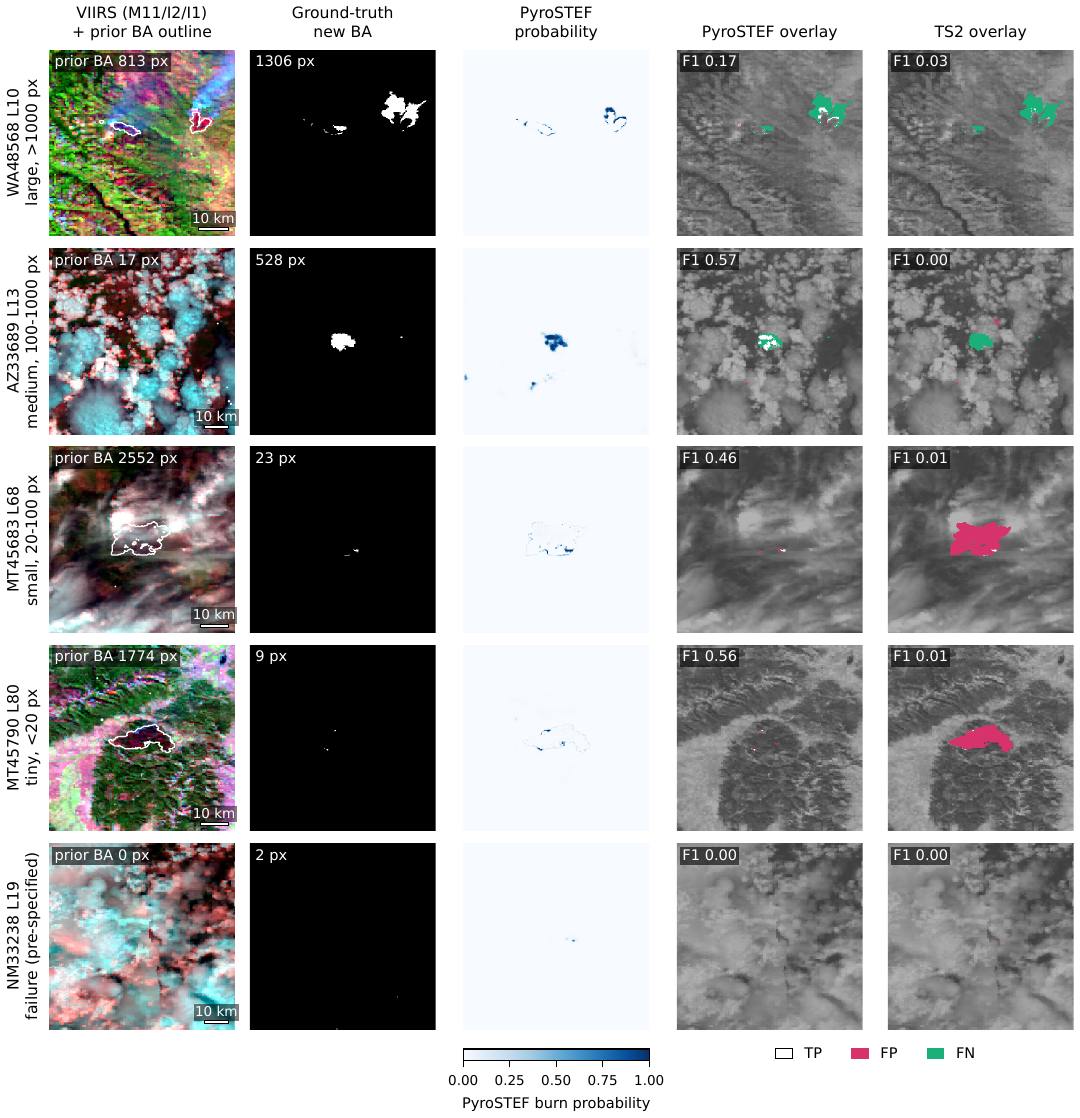}
		\caption{Seed-42 test predictions for five windows (rows). The first column shows VIIRS false color (R = M11, G = I2, B = I1; 2\% to 98\% stretch) with the outline of the BA mask over the six input days. The remaining columns show the benchmark-defined BA increment, the PyroSTEF probability, and the PyroSTEF and TS2 overlays at their validation-selected thresholds. Overlays mark TP in white, FP in magenta and FN in green on grey VIIRS. Per-panel F1 appears in the corner, and the scale bar is 10 km. Windows with $\geq$10\% of target pixels burned on an input day were excluded. Within each target-size bin, the window with the largest PyroSTEF $-$ TS2 F1 difference was chosen, with one window per fire, and a pre-specified failure case was added. The four contrast examples were selected using test results and are not representative of average performance; the additional row illustrates a failure case.}\label{fig:qual}
	\end{figure}

	Figure~\ref{fig:qual} shows seed-42 predictions for five test windows. To illustrate progression targets with limited overlap with historical BA masks, we considered windows in which fewer than 10\% of target pixels had been observed as burned on an input day. Four target-size bins were defined: more than 1000, 100 to 1000, 20 to 100 and fewer than 20 positive progression-target pixels. Within each bin, we chose the window with the largest F1 advantage of PyroSTEF over TS2, taking no more than one window per fire. A fifth row shows a pre-specified failure case (NM33238, target L19). Because the rows were selected using test results, they illustrate selected contrasts favorable to PyroSTEF and a failure case, rather than representative or average performance. In the two small-target rows, TS2 predicts much of the existing burn scar as new burning and produces large false-positive regions. PyroSTEF, by contrast, marks only a few pixels at the scar edge. The largest progression-target example (WA48568, target L10, 1306 pixels) is largely missed by both models, with F1 of 0.17 and 0.03.
	
	\unskip
	
	\subsection{Computational efficiency}
	PyroSTEF contains approximately 24.28 million parameters. Table~\ref{tab:parameter_efficiency} places its model size in the context of previously published progression architectures. Parameter count characterizes architectural scale but does not determine the computational cost of processing a sequence. To assess the computational implications of temporal fusion and observation history, we profile the four primary configurations under common hardware and measurement conditions. Table~\ref{tab:inference_efficiency} reports the measured model-only inference costs for these configurations.
	
	\begin{table}[H]
		\caption{Model size of PyroSTEF and published architectural parameter counts from TS-SatFire and SpaSE-UNet3D \cite{zhao2025tssatfire,mavros2026spase}. Published counts provide architectural context rather than measured sizes of the retrained implementations.}\label{tab:parameter_efficiency}
		\centering\small
		\begin{tabularx}{\textwidth}{X c l}
			\toprule
			\textbf{Architecture} & \textbf{Parameters (M)} & \textbf{Source}\\
			\midrule
			\textbf{PyroSTEF} & 24.28 & This study\\
			\midrule
			U-Net-3D & 31.7 & TS-SatFire\\
			SwinUNETR-3D & 33.2 & TS-SatFire\\
			UNETR-3D & 34.8 & TS-SatFire\\
			Attention U-Net-3D & 94.5 & TS-SatFire\\
			SpaSE-UNet3D (progression) & 24.28 & SpaSE-UNet3D\\
			\bottomrule
		\end{tabularx}
	\end{table}
	\unskip
	
	Inference profiling uses an NVIDIA A100 80 GB PCIe GPU, PyTorch 2.6.0 with CUDA 12.4 and cuDNN 9.1, batch size 1, and 256$\times$256 inputs with the history length of each configuration. Each model is evaluated using trained weights, evaluation mode and disabled gradient computation. After 20 warm-up passes, 100 forward passes are timed using CUDA events, excluding loading and preprocessing. Each model and precision combination is profiled in a separate process. We report FP32 with the default TF32 convolution setting and FP16 automatic mixed precision (AMP). The operation counts obtained with PyTorch's FLOP counter include convolution, matrix multiplication, and supported attention operations; element-wise operations are excluded, so the counts are lower bounds. One multiply-accumulate (MAC) is counted as two floating-point operations. Peak allocated memory is reported for AMP inference. Measurements were conducted on a shared computing node.
	
	\begin{table}[H]
		\caption{Measured model-only inference cost of the four primary configurations on a single A100 GPU. Latencies are mean $\pm$ SD over 100 timed forward passes after warm-up.}\label{tab:inference_efficiency}
		\centering\scriptsize
		\begin{tabularx}{\textwidth}{X c c c c c c}
			\toprule
			\textbf{Model} & \textbf{$T$} & \textbf{GMACs} & \shortstack{\textbf{FP32/TF32}\\\textbf{(ms)}} & \textbf{AMP (ms)} & \shortstack{\textbf{Peak memory}\\\textbf{(MiB)$^{a}$}} & \textbf{Micro-F1}\\
			\midrule
			PyroSTEF & 6 & 313.1 & $17.47\pm0.06$ & $12.19\pm0.04$ & 664 & 0.612\\
			ENV-0 & 6 & 313.1 & $17.47\pm0.05$ & $12.15\pm0.04$ & 664 & 0.541\\
			TS2 & 2 & 105.2 & $8.56\pm1.24$ & $8.59\pm1.67$ & 321 & 0.404\\
			UNIFORM & 6 & 313.1 & $17.48\pm0.05$ & $12.28\pm0.45$ & 664 & 0.235\\
			\bottomrule
		\end{tabularx}
		\tablefooter{$^{a}$ Peak allocated GPU memory during AMP inference. The four configurations each have approximately 24.28 M total parameters; UNIFORM freezes its seven temporal parameters. The counted operations exclude element-wise operations.}
	\end{table}
	\unskip
	
	Table~\ref{tab:inference_efficiency} shows that PyroSTEF and UNIFORM have the same operation count and allocated memory at the reported precision and closely comparable inference times. This supports the parameter-efficient nature of learned temporal weighting at a fixed history length. Compared with TS2, PyroSTEF processes three times as many observations and requires approximately three times as many counted MACs, with higher measured latency and memory. The comparison therefore supports negligible observed overhead relative to six-observation uniform fusion, rather than a universal runtime advantage over shorter-history models.
	
	\begin{table}[H]
		\caption{Training resources for the four primary configurations, recovered from five training runs per configuration on NVIDIA A100 80 GB PCIe GPUs. Times include per-epoch validation.}\label{tab:training_resources}
		\centering\small
		\begin{tabularx}{\textwidth}{X c c c}
			\toprule
			\textbf{Model} & \textbf{$T$} & \textbf{Time (min), mean $\pm$ SD} & \textbf{Peak allocated (GiB)}\\
			\midrule
			PyroSTEF & 6 & $302.3\pm39.7$ & 15.35\\
			ENV-0 & 6 & $303.6\pm83.3$ & 15.35\\
			TS2 & 2 & $125.1\pm27.7$ & 5.22\\
			UNIFORM & 6 & $293.5\pm55.0$ & 14.97\\
			\bottomrule
		\end{tabularx}
	\end{table}
	\unskip
	
	All 20 primary runs completed 60 epochs with batch size 8. As shown in Table~\ref{tab:training_resources}, longer histories increase training memory and time. Runs were conducted concurrently on a shared eight-GPU node, so elapsed-time differences should not be interpreted as isolated architectural overhead.
	
	\section{Discussion}\label{sec:discussion}
	\subsection{Learned temporal weighting}
	The results reveal that a longer observation history does not necessarily yield a better progression forecast. With equal temporal coefficients, the six-observation configuration performs worse than the two-observation configuration, whereas PyroSTEF achieves the highest micro-F1 using six observations. The initialization-paired comparison in Section~\ref{sec:results} supports learned temporal fusion as a means of improving the predictive use of historical features at fixed observation history and backbone design.
	
	The lower micro-F1 of six-observation uniform pooling (0.235) compared with two-observation uniform pooling (0.404) is consistent with temporal dilution. Increasing the history length from two to six observations reduces the fusion coefficient assigned to the most recent observation from 50\% to approximately 16.7\%. Older observations may contain less relevant fire-front and burned-area information, so averaging them equally may weaken recent evidence. In contrast, PyroSTEF assigns a mean coefficient of 61.6\% to the latest observation while retaining information from earlier observations. These coefficients quantify the direct weighting of decoder features rather than the total influence of an observation on the final prediction, because the backbone also permits global temporal interactions through SE gates. Because the two- and six-observation uniform configurations differ in history length, temporal dilution is a plausible interpretation of the observed difference rather than a separately isolated causal mechanism. Because $\ell_t+s p_t$ is not separately identifiable when $\ell_t$ is unconstrained, the recency pattern is expressed by the effective learned weights rather than the scalar $s$ alone.
	
	\subsection{Contribution and heterogeneity of environmental context}
	The ENV-0 ablation indicates a complementary contribution of environmental information within PyroSTEF, with a gain of 0.071 micro-F1 (13.1\% relative to ENV-0). The improvement varies across fires. Coarse meteorological products cannot resolve local wind fields or subpixel fire behavior, and terrain and vegetation variables change on different time scales. The joint removal experiment is distinct from TS-SatFire's single-feature zeroing analysis \cite{zhao2025tssatfire}. Differences in architecture, preprocessing, feature interactions, and the ablation design may explain the different findings; the present experiment does not isolate these mechanisms or establish the individual effects of particular environmental factors.
	
	\subsection{Pixel-level and fire-level evaluation}
	The discrepancy between E1 micro-F1 (0.612) and fire-level macro-F1 (0.405) highlights the importance of reporting both aggregation levels. An aggregate dominated by progression-rich fires may coexist with poor results on sparse fire fronts, truncated crops or empty targets. Similar evaluation concerns are central to the SpaSE label and cropping audit \cite{mavros2026spase}. Both metrics should therefore accompany model comparisons.
	
	\subsection{Positioning relative to prior work}
	PyroSTEF addresses the integration of temporally ordered, multisource evidence for wildfire progression forecasting. Whereas TS-SatFire establishes a benchmark with diverse convolutional and transformer baselines \cite{zhao2025tssatfire}, and SpaSE-UNet3D combines spatial-only feature extraction with uniform temporal pooling \cite{mavros2026spase}, PyroSTEF organizes spatial feature learning and global temporal fusion around the predictive relevance of historical observations. Its 0.208 absolute micro-F1 improvement over TS2 corresponds to a 51.5\% relative increase, although this comparison changes both history length and aggregation. The initialization-paired E1 versus UNIFORM contrast provides more direct evidence for learned temporal integration. Together with the environmental ablation, these results show the complementary roles of temporal evidence integration and environmental context within the evaluated framework. The matched-history inference measurements in Table~\ref{tab:inference_efficiency} show that this fusion does not materially increase measured model-only cost relative to uniform aggregation, while processing a longer history costs more than processing two observations.
	
	\subsection{Limitations and future directions}
	The present study evaluates benchmark-defined changes in observed burned area within spatial crops from a single held-out fire season. Refining progression targets using cumulative burned-area records could improve the distinction between newly burned regions and previously observed burned areas. Future controlled occlusion analyses of BA history and other input groups, together with cumulative progression targets, could help characterize the model's dependence on historical fire extent \cite{zeiler2014occlusion,geirhos2020shortcut}. Further assessment of environmental data availability at forecast issuance time, including the retained precipitation field and vegetation composite release dates, is needed before interpreting this retrospective benchmark as an operational forecast. Heterogeneous precipitation descriptors and nighttime raster layouts motivate further input harmonization. Directional remapping for combined geometric augmentations warrants validation. Circular interpolation of directional variables and categorical land-cover representations are additional preprocessing directions. Evaluation across additional fire seasons and geographic regions would help establish generalizability and operational applicability. Full-scene forecasting would also reduce the spatial restrictions associated with fixed-size input crops. Representative qualitative examples selected independently of model performance would complement the selected contrasts shown here. Group-wise environmental ablations could distinguish the contributions of vegetation, meteorology, topography, drought and fire danger, and land cover. Event-specific or spatially adaptive temporal weighting is another possible extension.
	
	\section{Conclusions}\label{sec:conclusion}
	This study introduced PyroSTEF, an integrated spatiotemporal forecasting framework that combines multispectral satellite observations, burned-area history, and environmental context through multiscale spatial representation learning and global temporal evidence fusion. Under the aligned TS-SatFire protocol, uniform aggregation yielded micro-F1 of 0.404 for two observations and 0.235 for six observations. PyroSTEF achieved 0.612 with six observations, outperforming the evaluated baselines. At fixed history length, the initialization-paired ablation yielded a micro-F1 gain of 0.386 for learned fusion. The resulting temporal coefficients emphasized recent observations while retaining contributions from earlier observations. Removing environmental covariates reduced micro-F1 to 0.541, demonstrating their complementary predictive value within the proposed framework. These results highlight that effective integration of historical observations and environmental information, rather than observation history length alone, is central to improving benchmark-defined progression forecasting. Further evaluation using cumulative burned-area targets and independent fire seasons is needed to establish performance on newly burned regions and operational generalizability.
	
	\backsec{Author Contributions}{Conceptualization, M.A.A.M.; methodology, M.A.A.M.; validation, N.R. and M.A.; investigation, M.A.A.M.; data curation, M.A.A.M.; writing-original draft, M.A.A.M.; writing-review and editing, N.R. and M.A.; visualization, M.A.A.M.; supervision, N.R. and M.A. All authors have read and agreed to the published version of the manuscript.}
	\backsec{Funding}{This material is based in part upon work supported by the National Science Foundation under Grant Nos. CNS-2018611 and MRI CNS-1920182, and by the Florida Department of Environmental Protection under Grant No. C-2104.}
	\backsec{Institutional Review Board Statement}{Not applicable; the study analyzes wildfire remote sensing data and involves no human participants or animals.}
	\backsec{Informed Consent Statement}{Not applicable.}
	\backsec{Data Availability Statement}{The TS-SatFire dataset is available at \url{https://www.kaggle.com/datasets/z789456sx/ts-satfire}. The project repository for source code, experimental protocol, aggregate results, and reproducibility documentation is \url{https://github.com/mazid-rafee/pyrostef}. Per-seed prediction outputs and trained model checkpoints are available from the corresponding author upon reasonable request.}
	\backsec{Acknowledgments}{The authors acknowledge the support of the Knight Foundation School of Computing and Information Sciences, Florida International University.}
	\backsec{Conflicts of Interest}{The authors declare no conflicts of interest.}
	\bibliographystyle{pyrostef}
	\bibliography{references,pyrostef_product_references}
\end{document}